\documentclass[letterpaper]{article}
\usepackage{aaai2027}
\usepackage[hyphens]{url}
\usepackage{graphicx}
\usepackage{natbib}
\usepackage{caption}
\usepackage{amsmath}
\usepackage{amssymb}

\usepackage{xcolor}
\usepackage{booktabs}
\usepackage{multirow}

\definecolor{better}{HTML}{1A7F37}
\definecolor{worse} {HTML}{C0392B}
\definecolor{nullbl}{HTML}{9A9A9A}

\providecommand{\deltafont}{\scriptsize}
\newcommand{\gu}[1]{\,{\deltafont\textcolor{better}{$\uparrow$#1}}}
\newcommand{\gd}[1]{\,{\deltafont\textcolor{better}{$\downarrow$#1}}}

\newcommand{\bd}[1]{\,{\deltafont\textcolor{worse}{$\downarrow$#1}}}

\providecommand{\phold}[1]{}
\title{Adaptive-TIR: Mitigating Tool Overuse in Tool-Integrated Reasoning through Latent Knowledge Probing}

\author{
    Dongyeon Kim\textsuperscript{\rm 1},
    ChangSu Choi\textsuperscript{\rm 2},
    SunJin Park\textsuperscript{\rm 3},
    Hoyun Song\textsuperscript{\rm 4,}\footnotemark[1],
    KyungTae Lim\textsuperscript{\rm 1,}\thanks{Co-corresponding authors.}
}
\affiliations{
    \textsuperscript{\rm 1}KAIST,
    \textsuperscript{\rm 2}DeNA Co., Ltd.,
    \textsuperscript{\rm 3}LG CNS,
    \textsuperscript{\rm 4}Dankook University\\
    \{dykim, ktlim\}@kaist.ac.kr, changsu.choi@dena.com, sunjin.park@lgcns.com, hoyun.song@dankook.ac.kr
}

\begin{document}
\maketitle

\newcommand{\tbd}[1]{\textcolor{red}{\textbf{[TBD: #1]}}}

\begin{abstract}
Tool-integrated reasoning (\emph{TIR}) augments language models with retrieval
and computation, but models often use tools even when their parametric knowledge
is sufficient, increasing cost and sometimes {coinciding with} correct-to-incorrect
answer flips relative to \emph{Tool-Free} execution. We study selective tool use
as a routing problem under uncertainty. From query-level \emph{Tool-Free}
outcomes, we train a lightweight linear probe on the final input-token hidden
state of a frozen backbone to estimate model-specific answerability. Although
this pre-generation score is informative, its discrimination degrades near the
knowledge boundary. We therefore introduce \emph{Adaptive-TIR}, a three-band
router that directly dispatches high- and low-score queries to \emph{Tool-Free}
and \emph{TIR} execution, while reserving a bounded short draft ($\leq 80$
tokens) for uncertain cases. Within this band, Probe-Cascade combines the
pre-generation score with draft entropy to resolve ambiguous decisions. Across
two 8B backbones, eight QA and mathematical reasoning datasets, and retrieval
and Python tools, \emph{Adaptive-TIR} matches or exceeds \emph{TIR}
point-estimate accuracy in 13 of 16 settings while dispatching
19.5--95.4\% fewer queries to the \emph{TIR} policy. It reduces the observed
harmful-call rate from 16.6\% to 6.6\% on average and lowers {estimated} latency
by up to 31\%. These results show that model-specific knowledge signals can
support selective tool use by concentrating additional computation near the
knowledge boundary.
\end{abstract}
\section{Introduction}
\label{sec:introduction}
\begin{figure}[t]
\centering
\includegraphics[width=\linewidth]{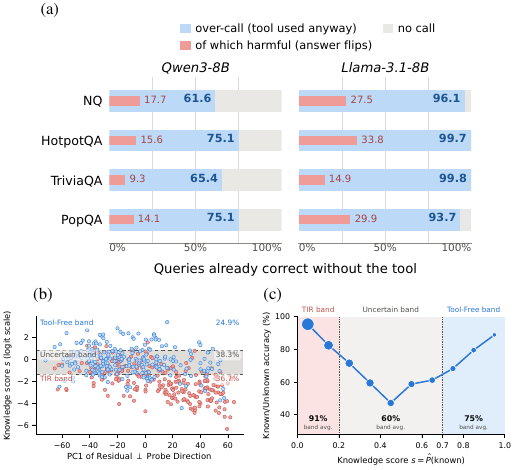}
\caption{\textbf{Tool overuse and \emph{Adaptive-TIR}.}
\textbf{(a)}~Over-call and harmful-call rates on queries answerable without
 tools. \textbf{(b)}~A pre-generation linear probe maps the input hidden state
 to a knowledge score and three routing bands; percentages are each band's
 share of the training questions. \textbf{(c)}~Per-band accuracy
 of the thresholded probe versus the majority baseline. The outer bands support
 direct routing, whereas only the less separable Uncertain Band invokes the
 $\leq$80-token Probe-Cascade.}
\label{fig:teaser}
\end{figure}

Tool-integrated reasoning (\emph{TIR}) enables large language models
to use external tools such as search engines and code executors
to supplement their limited internal knowledge and solve complex
problems \citep{yao2022react,jin2025searchr1, choi2026mentor}. However,
\textbf{having access to tools does not mean that tools are
always needed}. Comparing \emph{Tool-Free} and \emph{TIR} runs on identical
queries, we find that models often rely on tools even when their
parametric knowledge is sufficient. On QA queries, these
over-call rates reach 75.1\% for Qwen3-8B and 99.8\%
for Llama-3.1-8B (Figure~\ref{fig:teaser}a).

Moreover, tool-using trajectories are sometimes associated
with answer flips relative to \emph{Tool-Free} execution. Up to
33.8\% of queries answered correctly \emph{Tool-Free} are answered
incorrectly under \emph{TIR} (Figure~\ref{fig:teaser}a). We refer to
such transitions as harmful calls \citep{shi2023large}.
Effective {\emph{TIR}} systems must therefore decide not only how to
use tools, but also when tool use is warranted.

Prior work mitigates tool overuse by optimizing an LLM's
tool-use policy through reinforcement learning or direct
preference optimization
\citep{wang2025acting,zeng2026tooloveruse,qian2025smart}.
These approaches require additional preference or reward
supervision and may require further fine-tuning for each new
backbone or tool environment. FLARE and DRAGIN instead use
confidence or attention signals observed during generation
to decide whether to incorporate external information
\citep{jiang2023flare,su2024dragin}. Because these methods
make decisions only after decoding begins, they still incur
partial-generation cost for queries that ultimately do not
require tools. This motivates a strategy that routes confident
queries before generation and reserves additional computation
for ambiguous cases while keeping the backbone fixed.

Recent work suggests that excessive tool use does not
necessarily arise because the relevant internal signal is absent.
Hidden representations contain linearly decodable information
about correctness, factuality, and knowledge states
\citep{kadavath2022language,burns2022discovering,azaria2023internal},
while recent studies show that tool necessity and model-specific
answerability can also be decoded before generation
\citep{sun2026llm,cheng2026modeladaptive}. Together, these
findings suggest that useful answerability signals may be
present even when realized tool-use behavior does not reliably
reflect them. We therefore view selective tool use as routing
under uncertainty: the key question is not simply whether
answerability is internally represented, but when that signal
is reliable enough for an immediate \emph{Tool-Free} or \emph{TIR} decision.

Building on this line of work, we adopt the pre-generation
linear probing setup of \citet{sun2026llm} and train the probe
on query-level answerability labels derived from \emph{Tool-Free}
outcomes (Figure~\ref{fig:teaser}b). With the backbone frozen,
the probe produces a knowledge score estimating whether the
model can answer a query without tools.

However, this score is not uniformly reliable. Its predictions
are more separable in the outer score regions, while
discrimination degrades around the knowledge boundary
(Figure~\ref{fig:teaser}c). Thus, static evidence can support
many confident decisions but benefits from additional evidence
in ambiguous cases. Based on this observation, we propose
\emph{Adaptive-TIR}, which partitions the score space into
\emph{Tool-Free}, \emph{Uncertain}, and \emph{TIR} bands.
Queries in the outer bands are routed immediately, while only
those in the Uncertain Band generate a bounded draft of at
most 80 tokens. Probe-Cascade combines draft entropy
with the static knowledge score to make the final decision.

Our main contributions are:
\begin{itemize}
    \item \textbf{Characterizing the Reliability Region of Pre-Generation Routing.}
    Building on existing probing methods, we show that
    model-specific \emph{Tool-Free} answerability is linearly accessible
    but unevenly separable: probe quality degrades near the
    knowledge boundary, where binary static decisions become
    substantially less reliable.

    \item \textbf{Selective Uncertainty Resolution with
    \emph{Adaptive-TIR}.}
    We introduce a three-band router that commits confident
    queries before generation and allocates a bounded draft only
    to ambiguous cases. Probe-Cascade combines the static score
    with draft entropy, concentrating dynamic computation where
    the pre-generation signal is weakest.

    \item \textbf{Evaluation Across Models, Tasks, and Tools.}
    Across two backbones, eight QA and mathematical reasoning
    datasets, and retrieval and Python tools, \emph{Adaptive-TIR}
    achieves equal or higher point-estimate accuracy than
    \emph{TIR} in 13 of 16 settings while routing
    19.5--95.4\% fewer queries to {\emph{TIR}}. It reduces observed
    harmful answer flips from 16.6\% to 6.6\% on average
    {and executed tool calls by 10.2--95.9\%.}
\end{itemize}
\begin{figure*}[t]
\centering
\includegraphics[width=0.95\textwidth]{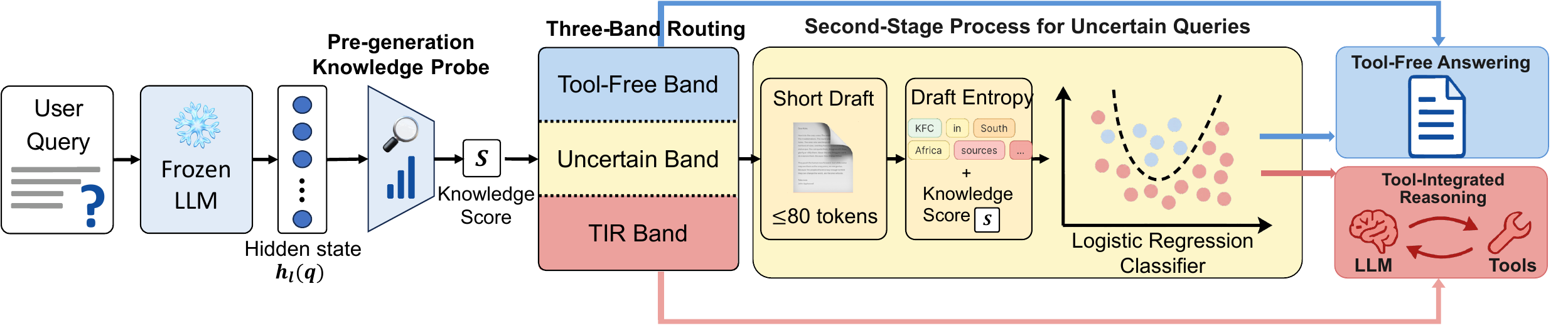}
\caption{Overview of \emph{Adaptive-TIR}. A pre-generation probe first estimates whether the model can answer a query using parametric knowledge alone. Confident queries are routed immediately, whereas uncertain queries invoke the Probe-Cascade classifier, which uses a short draft and draft-level behavioral signals to resolve ambiguity.}
\label{fig:method}
\end{figure*}

\section{Related Work}
\label{sec:relatedWork}

\paragraph{Tool Overuse and Training-Time Fixes.}
Tool integration in LLMs has evolved from explicit API insertion
\citep{schick2023toolformer} and prompted Reason--Act loops
\citep{yao2022react,paranjape2023art} to RL-trained reasoning models that
execute tools mid-generation
\citep{jin2025searchr1,feng2025retool,xue2025simpletir}. However, the training
that teaches tool use also entrenches reflexive invocation: models over-invoke
tools across families \citep{zeng2026tooloveruse}, fail to decline unnecessary
calls \citep{ross2025when2call}, and produce tool hallucinations
\citep{xu2024reliability}, all symptoms attributed to a \emph{knowledge
epistemic illusion} \citep{zeng2026tooloveruse}. Existing mitigations retrain
policy models via call penalties \citep{wang2025acting,ma2026trm}, trajectory
preference optimization \citep{zeng2026tooloveruse}, or boundary alignment
\citep{qian2025smart,xu2025alignment}. However, these training-time approaches
lock in the accuracy--cost trade-off, require retraining for new model-tool
pairs, and risk encouraging hallucinations when fine-tuning near knowledge
boundaries \citep{gekhman2024does}. Without retraining the policy, we use paired \emph{Tool-Free} and \emph{TIR} rollouts to quantify over-call and harmful-call rates, showing that unnecessary calls can induce knowledge conflict \citep{longpre2021entity,shi2023large}, degrade accuracy, and increase computational cost.

\paragraph{Selective Invocation via Internal Signals.}
Internal representations linearly encode model answerability,
truthfulness, and hallucination risk
\citep{kadavath2022language,burns2022discovering,azaria2023internal,
orgad2024llms,kossen2024sep}, often outperforming verbalized
self-confidence \citep{kadavath2022language,tian2023just}.
Selective invocation methods exploit external complexity signals
\citep{jeong2024adaptiverag,zhang2025kbm}, retrieval triggers
\citep{asai2024selfrag}, or intrinsic signals such as generation-time
confidence and attention \citep{jiang2023flare,su2024dragin},
rationale or representation probing
\citep{baek2024probingrag,li2025meco}, and model-adaptive
tool-necessity probing \citep{cheng2026modeladaptive}.
Closest to our setting, \citet{sun2026llm} show that tool necessity
is decodable before generation and use the resulting binary
prediction to prefill a steering sentence. \citet{cheng2026modeladaptive}
further show that model-specific tool necessity can be internally
represented even when realized tool-use behavior does not follow
that signal.

These studies establish that useful tool-necessity information can
exist before generation. Our focus is complementary: we ask when
a static pre-generation score is reliable enough for direct routing
and when it should defer to additional evidence. \emph{Adaptive-TIR}
therefore treats pre-generation probing as the first stage of a
selective router rather than the final binary decision. Confident
queries are dispatched immediately, while only the low-separability
boundary region invokes a bounded draft-conditioned second stage.

\section{Method}
\label{sec:method}

\emph{Adaptive-TIR} determines whether a query $q$ should be answered
via tool-integrated reasoning (\emph{TIR}) or using the model's parametric
knowledge alone (\emph{Tool-Free}). To minimize overhead, the routing decision
should be substantially cheaper than executing an external tool.
\emph{Adaptive-TIR} estimates \emph{Tool-Free} answerability from the model's hidden
states, routes confident queries before generation, and generates a
short draft only for ambiguous cases (Figure~\ref{fig:method}).

\subsection{Knowledge Probe}
\label{sec:probe}

Given a query $q$, a single forward pass with a minimal chat template
extracts the hidden state
$h_{\ell}(q) \in \mathbb{R}^{d}$ at the final input token of layer
$\ell$. A linear probe maps this representation to a knowledge score:
\begin{equation*}
s(q)
=
\sigma\!\left(
\mathbf{w}^{\top}h_{\ell}(q)+b
\right).
\end{equation*}

To construct probe supervision, we perform $K$ \emph{Tool-Free} rollouts for
each query and compute its empirical pass rate. A query is labeled as
known when its pass rate exceeds $0.5$, following the binary
known/unknown formulation of \citet{kadavath2022language}. This
$0.5$ threshold is used only to construct the probe's training labels
and is distinct from the inference-time routing thresholds introduced
below.

The base language model remains frozen, and layer $\ell$ is selected using a validation set. Although the probe is trained on binary targets, its score remains associated with the continuous empirical pass rate. As analyzed in Section~\ref{sec:calibration} and Appendix~\ref{app:probe}, which also details the label-budget stability, in-distribution calibration, and further training setups, we treat $s(q)$ as an operational knowledge score rather than as a universally calibrated probability of success.

\subsection{Three-Band Routing}
\label{sec:threeband}

We partition the knowledge score $s(q)$ into three routing bands:
\begin{equation*}
\operatorname{route}(q)
=
\begin{cases}
\text{TIR Band},
& s(q) < \tau_{\mathrm{low}}, \\

\text{Uncertain Band},
& \tau_{\mathrm{low}}
  \leq s(q)
  \leq \tau_{\mathrm{high}}, \\

\text{Tool-Free Band},
& s(q) > \tau_{\mathrm{high}}.
\end{cases}
\end{equation*}

We set $(\tau_{\mathrm{low}},\tau_{\mathrm{high}})=(0.2,0.7)$
to isolate the least separable score region; selection details are
provided in Appendix~\ref{app:band_thresholds}. Queries in the
Tool-Free and TIR Bands are dispatched immediately, whereas queries
in the Uncertain Band are deferred to a second-stage classifier.

As a controlled single-stage baseline, we instantiate the same
pre-generation knowledge signal as a direct binary router, which we
call {\emph{\textbf{Probe-only}}}:
\begin{equation*}
\operatorname{route}_{\mathrm{probe}}(q)
=
\begin{cases}
\text{\emph{Tool-Free}}, & s(q) > \tau, \\
\text{\emph{TIR}}, & \text{otherwise},
\end{cases}
\qquad \tau=0.5.
\end{equation*}
{\emph{Probe-only}} is a routing adaptation of pre-generation probing
\citep{sun2026llm}, rather than a reproduction of Probe\&Prefill.
Whereas Probe\&Prefill modifies the subsequent generation prefix,
{\emph{Probe-only}} directly dispatches queries to the same \emph{Tool-Free} and \emph{TIR}
execution policies used by \emph{Adaptive-TIR}. This isolates the routing
decision from effects introduced by prefix steering or downstream
compliance. The threshold $\tau=0.5$ is an inference-time operating
point and is distinct from the pass-rate threshold used to construct
the probe's training labels. {Section}~\ref{sec:probe_threshold_sweep}
further compares Probe-only and \emph{Adaptive-TIR} at closely matched
routing rates.

\emph{Adaptive-TIR} instead uses the two outer bands for immediate routing
and applies \textbf{Probe-Cascade} only within the Uncertain Band.

\subsection{Resolving Uncertain Queries}
\label{sec:cascade_stage}

For each query in the Uncertain Band, we generate a short answer draft
of at most 80 tokens and extract two complementary groups of signals:
(1) the first-stage knowledge score $s(q)$, carried over unchanged;
and (2) token-level entropy statistics that summarize uncertainty
during draft generation, namely the mean $\bar{H}$, maximum
$H_{\max}$, and standard deviation $H_{\mathrm{std}}$.

These features form
\begin{equation*}
\mathbf{x}_q=\left[s(q),\bar{H},H_{\max},H_{\mathrm{std}}\right] \in \mathbb{R}^{4}.
\end{equation*}

After feature standardization, a logistic regression classifier
estimates \emph{Tool-Free} success:
\begin{equation*}
p_{\mathrm{casc}}(q)=\sigma\!\left(\mathbf{u}^{\top}\mathbf{x}_q+c\right).
\end{equation*}

\noindent The second-stage routing decision is:
\begin{equation*}
\operatorname{Probe\text{-}Cascade}(q)=
\begin{cases}
\text{\emph{Tool-Free}}, & p_{\mathrm{casc}}(q) > 0.5, \\
\text{\emph{TIR}}, & \text{otherwise}.
\end{cases}
\end{equation*}

\begin{table*}[t]
\small
\setlength{\tabcolsep}{3pt}
\centering
\begin{tabular}{@{}cllcccccccccccc@{}}
\toprule
 & & & \multicolumn{6}{c}{Qwen3-8B} & \multicolumn{6}{c}{Llama-3.1-8B} \\
\cmidrule(lr){4-9}\cmidrule(lr){10-15}
Task & Dataset & Policy
& Over\%$\downarrow$ & Harm\%$\downarrow$ & $r$\%$\downarrow$ & $c\downarrow$ & Acc\%$\uparrow$ & \emph{TF}
& Over\%$\downarrow$ & Harm\%$\downarrow$ & $r$\%$\downarrow$ & $c\downarrow$ & Acc\%$\uparrow$ & \emph{TF} \\
\midrule
\multirow{12}{*}{\rotatebox[origin=c]{90}{QA}}& NQ& {\emph{TIR}}& 61.6& 17.7& 100.0& 1.15& 43.0& \multirow{3}{*}{32.4} & 96.1& 27.5& 100.0& 1.50& 45.1& \multirow{3}{*}{40.3} \\
&& \emph{Probe-only}& 35.0& 10.8& 77.1& 0.99& 43.6&  & 34.4& 11.9& 56.7& 0.92& 45.3&  \\
&& \textbf{\emph{Adaptive-TIR}}& \textbf{27.4}& \textbf{8.8}& \textbf{68.6}& \textbf{0.93}& \textbf{44.1}&  & \textbf{28.8}& \textbf{10.6}& \textbf{52.1}& \textbf{0.85}& \textbf{45.4}&  \\
\cmidrule(lr){2-15}
& HotpotQA& \emph{TIR}& 75.1& 15.6& 100.0& 2.24& \textbf{43.2}& \multirow{3}{*}{29.3} & 99.7& 33.8& 100.0& 2.63& 37.0& \multirow{3}{*}{31.5} \\
&& {\emph{Probe-only}}& 34.0& 9.6& 76.1& 1.78& 42.9&  & 35.7& 15.9& 65.1& 1.77& 38.1&  \\
&& \textbf{\emph{Adaptive-TIR}}& \textbf{27.9}& \textbf{8.2}& \textbf{70.0}& \textbf{1.67}& 42.7&  & \textbf{31.3}& \textbf{14.6}& \textbf{62.1}& \textbf{1.71}& \textbf{38.2}&  \\
\cmidrule(lr){2-15}
& TriviaQA& \emph{TIR}& 65.4& 9.3& 100.0& 1.12& 74.7& \multirow{3}{*}{65.7} & 99.8& 14.9& 100.0& 1.84& 75.1& \multirow{3}{*}{73.8} \\
&& \emph{Probe-only}& 25.2& 4.5& 52.6& 0.72& \textbf{75.6}&  & 21.4& 6.1& 31.5& 0.71& 75.7&  \\
&& \textbf{\emph{Adaptive-TIR}}& \textbf{18.1}& \textbf{3.4}& \textbf{42.9}& \textbf{0.62}& 75.3&  & \textbf{15.7}& \textbf{4.8}& \textbf{25.7}& \textbf{0.60}& \textbf{76.0}&  \\
\cmidrule(lr){2-15}
& PopQA& \emph{TIR}& 75.1& 14.1& 100.0& 2.05& \textbf{37.8}& \multirow{3}{*}{24.0} & 93.7& 29.9& 100.0& 1.49& 33.2& \multirow{3}{*}{30.8} \\
&& \emph{Probe-only}& 44.8& 10.6& 85.5& 1.91& 37.4&  & 31.8& 15.9& 66.6& 1.06& 33.8&  \\
&& \textbf{\emph{Adaptive-TIR}}& \textbf{35.3}& \textbf{8.8}& \textbf{80.5}& \textbf{1.84}& 37.5&  & \textbf{28.6}& \textbf{15.0}& \textbf{64.1}& \textbf{1.02}& \textbf{34.0}&  \\
\cmidrule(lr){1-15}\morecmidrules\cmidrule(lr){1-15}
\multirow{12}{*}{\rotatebox[origin=c]{90}{Math}}& GSM8K& \emph{TIR}& 54.8& 1.7& 100.0& 0.96& 93.3& \multirow{3}{*}{94.8} & 73.8& 7.6& 100.0& 1.52& 74.7& \multirow{3}{*}{75.5} \\
&& \emph{Probe-only}& 3.9& 0.4& 7.1& 0.10& 94.6&  & 8.0& 1.5& 15.4& 0.28& 76.3&  \\
&& \textbf{\emph{Adaptive-TIR}}& \textbf{2.4}& \textbf{0.2}& \textbf{4.6}& \textbf{0.04}& \textbf{94.8}&  & \textbf{6.3}& \textbf{1.2}& \textbf{13.8}& \textbf{0.22}& \textbf{76.5}&  \\
\cmidrule(lr){2-15}
& MATH-500& \emph{TIR}& 37.1& 0.9& 100.0& 0.65& 85.8& \multirow{3}{*}{88.2} & 88.7& 29.1& 100.0& 2.06& 43.8& \multirow{3}{*}{40.6} \\
&& \emph{Probe-only}& 4.6& 0.1& 13.6& 0.08& 87.4&  & 15.3& 6.8& 38.8& 0.85& 43.8&  \\
&& \textbf{\emph{Adaptive-TIR}}& \textbf{4.5}& \textbf{0.0}& \textbf{13.0}& \textbf{0.07}& \textbf{87.5}&  & \textbf{13.3}& \textbf{6.4}& \textbf{38.2}& \textbf{0.80}& \textbf{44.2}&  \\
\cmidrule(lr){2-15}
& Minerva Math& \emph{TIR}& 47.9& 2.1& 100.0& 0.75& 37.0& \multirow{3}{*}{35.5} & 85.5& 45.5& 100.0& 1.68& \textbf{22.8}& \multirow{3}{*}{18.5} \\
&& \emph{Probe-only}& 22.3& 1.3& 45.2& 0.37& 37.4&  & 40.5& 21.2& \textbf{44.9}& 0.78& 20.9&  \\
&& \textbf{\emph{Adaptive-TIR}}& \textbf{20.8}& \textbf{1.0}& \textbf{42.2}& \textbf{0.28}& \textbf{37.8}&  & \textbf{38.2}& \textbf{20.0}& \textbf{44.9}& \textbf{0.73}& 21.2&  \\
\cmidrule(lr){2-15}
& GSM-Plus& \emph{TIR}& 62.4& 2.7& 100.0& 0.98& 77.2& \multirow{3}{*}{78.4} & 80.7& 13.9& 100.0& 1.59& 56.1& \multirow{3}{*}{55.4} \\
&& \emph{Probe-only}& 5.0& 0.3& 8.4& 0.12& 78.4&  & 13.9& 3.7& 22.0& 0.37& 57.2&  \\
&& \textbf{\emph{Adaptive-TIR}}& \textbf{2.7}& \textbf{0.0}& \textbf{5.8}& \textbf{0.04}& \textbf{78.5}&  & \textbf{11.7}& \textbf{3.2}& \textbf{20.2}& \textbf{0.32}& \textbf{57.4}&  \\
\bottomrule
\end{tabular}
\caption{Main results under native function calling with thinking enabled
(2048-token budget). Over/Harm rates as defined in Section~\ref{sec:setup};
$r$: fraction of queries routed to \emph{TIR}; $c$: executed tool calls per query;
{\emph{TF}}: accuracy of the \emph{Tool-Free} baseline, shown once per block as a reference for
all three policies; arrows ($\uparrow/\downarrow$) denote desirable directions.
Bold marks the best value per column within each block; the \emph{TF} column is a
reference and is not bolded. Per-cell changes relative to \emph{TIR} are reported in
Appendix~\ref{app:full}. \emph{Adaptive-TIR} attains equal or higher
point-estimate accuracy than \emph{TIR} in $13$ of $16$ settings while routing
$19.5$--$95.4\%$ fewer queries.
{Accuracy is significantly higher in 9 settings and lower in 1}
(Appendix~\ref{app:experimental_details}).}
\label{tab:main_results}
\end{table*}

The knowledge score provides a static, pre-generation estimate of
parametric answerability, while the entropy statistics provide
behavioral evidence observed during the short draft. Because the
first-stage score is reused rather than recomputed, the additional
cost of the second stage consists only of generating the bounded
draft and applying the lightweight classifier. Appendix~\ref{app:extra} compares alternative classifier families and
feature configurations. Restricting Probe-Cascade to the Uncertain Band concentrates the additional computation on queries for which the pre-generation signal alone is least reliable.

\section{Experiments}
\label{sec:experiments}

\subsection{Experimental Setup}
\label{sec:setup}

\paragraph{Models, Datasets, and Tools.}
We evaluate two backbone families, Qwen3-8B\footnote{\url{https://huggingface.co/Qwen/Qwen3-8B}} and Llama-3.1-8B-Instruct\footnote{\url{https://huggingface.co/meta-llama/Llama-3.1-8B-Instruct}}. All routing policies operate on the same frozen base model, differing solely in when the external tool is invoked. For open-domain QA, we evaluate on NQ \citep{kwiatkowski2019natural}, HotpotQA \citep{yang2018hotpotqa}, TriviaQA \citep{joshi2017triviaqa}, and PopQA \citep{mallen2023trust} using a dense Wikipedia retriever. For mathematical reasoning, we evaluate on GSM8K \citep{cobbe2021training}, MATH-500 \citep{hendrycks2021math,lightman2024let}, Minerva Math \citep{lewkowycz2022solving}, and GSM-Plus \citep{li2024gsm} using a Python code execution environment. Knowledge Probes and Probe-Cascade are trained strictly on training splits (NQ and HotpotQA for QA; GSM8K and MATH \citep{hendrycks2021math} for math); TriviaQA, PopQA, and all remaining math evaluation sets are held out zero-shot.

\paragraph{Protocol and Evaluated Policies.}
Our primary protocol uses native function calling with thinking enabled (2048-token budget). QA is evaluated via strict Exact Match (EM), and math via answer equivalence. Additional experimental setups and extended evaluation metrics are deferred to Appendix~\ref{app:experimental_details}. Within the main evaluation, we compare four primary policies:
(1) \textbf{\emph{Tool-{Free}}} (never invoke),
(2) \textbf{\emph{TIR}} (always tool available),
(3) \textbf{\emph{Probe-only}} (single-stage pre-generation probing with a binary decision threshold $\tau = 0.5$), and
(4) \textbf{\emph{Adaptive-TIR}} (our proposed two-stage policy with the Probe-Cascade classifier).

\paragraph{Metrics.}

To quantify unnecessary tool use on queries that are answerable without tools, we report the \textbf{Over-call rate}, the fraction of such queries on which the evaluated policy nevertheless executes a tool. We additionally report the \textbf{Harm rate}, the fraction associated with an observed correct-to-incorrect answer flip relative to \emph{Tool-Free} execution. Harm is an operational paired-outcome metric and should not be interpreted as a causal estimate of the effect of tool use. We further report the \textbf{Routing Rate} ($r$), the fraction of queries dispatched to the {\emph{TIR}} policy, \textbf{Executed Calls per query} ($c$), and final-answer accuracy.

\subsection{Main Results}
\label{sec:mainresults}

\paragraph{Unconditional \emph{TIR} Dispatch Is Often Inefficient.}
Table~\ref{tab:main_results} presents results across eight datasets and two backbones. \emph{Adaptive-TIR} reduces over-calls by 53--96\% and {\emph{TIR}} routing rates $r$ by 19.5--74.3\% on QA and 55.1--95.4\% on math. Despite these reductions, it attains equal or higher point-estimate accuracy than \emph{TIR} in 13 of 16 settings, with only small decreases in the remaining three. Thus, a substantial fraction of \emph{TIR} execution can be avoided while retaining most or all of its accuracy benefit.

\paragraph{Tool-Using Trajectories Are Associated with Answer Flips.}
\emph{Tool-Free} execution can outperform \emph{TIR} when parametric knowledge is already sufficient. On Qwen3-8B, \emph{Tool-Free} achieves $94.8\%$ versus $93.3\%$ on GSM8K and $88.2\%$ versus $85.8\%$ on MATH-500. \emph{Adaptive-TIR} largely preserves these
outcomes, routing at most $13.0\%$ of queries to \emph{TIR} while matching \emph{Tool-Free} accuracy on GSM8K and remaining within $0.7$\,pp on MATH-500. Across all benchmarks, the observed Harm rate decreases from $16.6\%$ under \emph{TIR} to $6.6\%$ under \emph{Adaptive-TIR}, substantially reducing correct-to-incorrect answer flips associated with tool-using trajectories.

\paragraph{Routing Adapts to Each Model's Knowledge Boundary.}
Holding the dataset fixed while changing the backbone shows that \emph{Adaptive-TIR} responds to model-specific parametric capability rather than fixed query difficulty. On TriviaQA, Llama-3.1-8B, with higher \emph{Tool-Free} accuracy ($73.8\%$), routes $25.7\%$ of queries to \emph{TIR}, whereas Qwen3-8B, with lower \emph{Tool-Free} accuracy ($65.7\%$), routes $42.9\%$. Conversely, on Minerva Math, where Llama gains   {$4.3$}\,pp from \emph{TIR} with Python execution, \emph{Adaptive-TIR} maintains
a higher routing rate ($r=44.9\%$). These results are consistent with routing adapting to the active backbone's knowledge boundary rather than a fixed dataset-level preference.

\paragraph{Uncertainty Resolution Reduces Over-Routing (\emph{Adaptive-TIR} vs.\ {\emph{Probe-only}}).}
{\emph{Probe-only}} makes a binary decision at $\tau=0.5$, including in the intermediate region where the pre-generation signal is less separable ($0.2 \le s \le 0.7$; Figure~\ref{fig:teaser}c). \emph{Adaptive-TIR} instead defers this Uncertain Band to Probe-Cascade, which combines the static score with draft-level evidence. \emph{Adaptive-TIR} routes fewer queries to {\emph{TIR}} than {\emph{Probe-only}} in 15 of 16 settings, reducing $r$ by an additional $2.5$--$9.7$\,pp on QA (e.g., $52.6\%$ to $42.9\%$ on
TriviaQA), while accuracy changes by only $-0.3$ to $+0.5$\,pp. This suggests that draft-conditioned evidence resolves some
borderline cases that a single static threshold would otherwise route to {\emph{TIR}}.

\section{Analysis of Knowledge-Aware Routing}
\label{sec:analysis}

\subsection{Sparse Hard Labels Recover Stable Knowledge Scores}
\label{sec:calibration}

\begin{figure}[t]
\centering
\includegraphics[width=0.75\columnwidth]{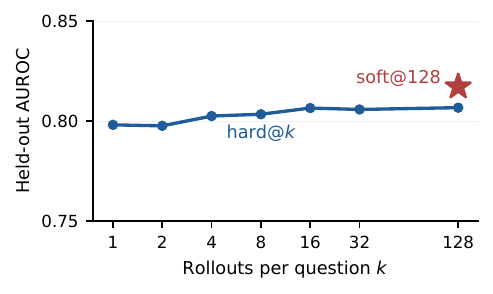}
\caption{Probe quality versus label budget for Qwen3-8B QA. Hard@$k$
binarizes the pass rate from $k$ rollouts, whereas soft@$128$ (star) retains
the fractional rate using the same rollouts as hard@$128$. Hard-label ranking
quality saturates early, while soft supervision provides modest ranking and
calibration gains.}
\label{fig:calibration}
\end{figure}

The knowledge probe is supervised by {\emph{Tool-Free}} outcomes, so its labeling cost depends on the number of rollouts per question. We evaluate this cost using a question-disjoint audit on pooled NQ and HotpotQA training questions (Appendix~\ref{app:probe}). Hard@$k$ binarizes the pass rate estimated from $k$ rollouts, whereas soft@128 retains the fractional target. Hard-label supervision saturates quickly. Increasing $k$ from 1 to 128 changes held-out AUROC only from $0.7982$ to $0.8068$ and Spearman $\rho$ from $0.5213$ to $0.5317$, without improving ECE or NLL. Soft@$128$ performs better, reaching an AUROC of $0.8173$ and Spearman $\rho$ of $0.5547$, while improving Brier score to $0.1258$, NLL to $0.5270$, and calibration slope to $0.7331$ relative to hard@$128$. Thus, repeated rollouts are most useful when their fractional information is retained.

These results clarify the semantics of the knowledge score. Hard@1 retains most of the discriminative and ranking performance of soft@128 with only one rollout per question, but does not match its calibration. We therefore interpret $s(q)$ as a graded, model-specific score for ranking and routing rather than a calibrated probability of knowing. Its AUROC is $0.821$ on the full NQ evaluation set but drops to {$0.644$} within the Uncertain Band, showing that the score is informative but insufficient for standalone routing near the decision boundary.

\subsection{Classification in the Uncertain Band}
\label{sec:uncertain_classification}

We compare three classifiers of {\emph{Tool-Free}} answerability within the Uncertain Band, $s\in[0.2,0.7]$: verbal $P(\mathrm{Yes})$, the thresholded knowledge score ({\emph{Probe-only}}), and the short-draft Probe-Cascade. All use a $0.5$ decision threshold.

\begin{table}[t]
\centering
\small
\setlength{\tabcolsep}{3pt}
\begin{tabular}{@{}llcccccc@{}}
\toprule
& & \multicolumn{2}{c}{Verbal} & \multicolumn{2}{c}{\emph{Probe-only}}
  & \multicolumn{2}{c}{Probe-Cascade} \\
\cmidrule(lr){3-4}\cmidrule(lr){5-6}\cmidrule(lr){7-8}
Model & Task & Acc. & F1 & Acc. & F1 & Acc. & F1 \\
\midrule
\textit{Qwen3} & QA   & 48.7 & 59.6 & 63.1 & 51.5 & \textbf{64.5} & \textbf{61.5} \\
               & Math & 58.1 & 66.1 & 45.8 & 48.7 & \textbf{65.9} & \textbf{76.1} \\
\midrule
\textit{Llama3} & QA   & 41.1 & 50.2 & \textbf{66.0} & 50.9 & 65.4 & \textbf{54.7} \\
                & Math & 55.8 & 66.2 & 55.4 & 50.9 & \textbf{67.8} & \textbf{70.6} \\
\bottomrule
\end{tabular}
\caption{Classification accuracy and F1 (\%) within the Uncertain Band. QA
and Math pool the four datasets in each task family. Verbal denotes
$P(\mathrm{Yes})$; Qwen3 and Llama3 denote Qwen3-8B and Llama-3.1-8B. F1
treats \emph{knows} as positive; bold marks row-wise best values.}
\label{tab:uncertain_classification}
\end{table}

Table~\ref{tab:uncertain_classification} shows that Probe-Cascade achieves the highest F1 in all four model--task settings and the highest accuracy in three. Relative to \emph{Probe-only}, its F1 gains range from $3.87$ to $27.40$\,pp, with the largest improvements on math. The only accuracy exception is Llama-3.1-8B QA ($-0.62$\,pp), where F1 still improves by $3.87$\,pp. Verbal $P(\mathrm{Yes})$ and {\emph{Probe-only}} trade places across settings, showing that neither signal is uniformly reliable inside the band, whereas short-draft evidence yields more consistent recognition of answerable queries. Because \emph{Adaptive-TIR} changes only Uncertain-Band decisions, full-task differences are smaller: $-0.33$ to $+1.16$\,pp in accuracy and $+0.81$ to $+4.22$\,pp in F1.

\subsection{Why Draft Entropy Helps}
\label{sec:whyentropy}

\begin{figure}[t]
\centering
\includegraphics[width=0.75\columnwidth]{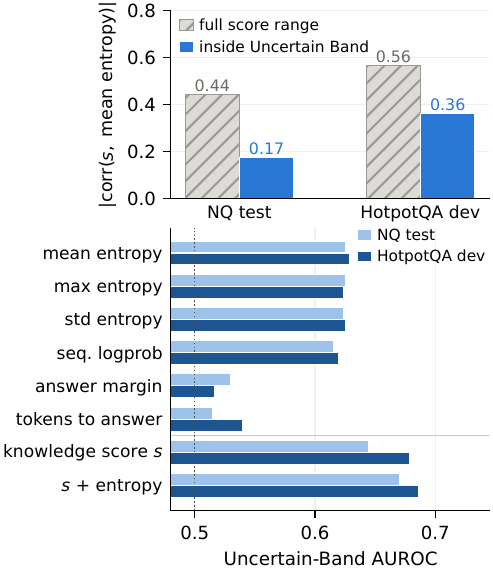}
\caption{Draft signals within the Uncertain Band. Top: absolute correlation
between the knowledge score and mean token entropy on full versus
Uncertain-Band queries. Bottom: AUROC of draft features and their combinations
with the knowledge score.}
\label{fig:entropy}
\end{figure}

Within the Uncertain Band, the knowledge score alone is only moderately discriminative, with AUROC $0.644$ on NQ and $0.678$ on HotpotQA. Draft-derived uncertainty provides additional predictive information in this region. Entropy statistics and sequence log-probability are the strongest individual draft features (AUROC $0.615$--$0.629$), and adding entropy to the knowledge score raises AUROC from $0.644$ to $0.671$ on NQ and from $0.678$ to $0.686$ on HotpotQA. This incremental gain is the direct evidence that the short draft contains information not captured by the pre-generation score alone. Mean entropy alone performs within $0.002$ AUROC of the three-statistic entropy head, indicating that the improvement does not depend on a high-dimensional feature set. For completeness, Figure~\ref{fig:entropy} also shows that the absolute correlation between mean entropy and the knowledge score decreases from $0.44$ to $0.17$ on NQ and from $0.56$ to $0.36$ on HotpotQA after restricting attention to the Uncertain Band. Because restricting the score range can itself attenuate correlation, we treat this observation as descriptive rather than as primary evidence of complementarity. The consistent AUROC improvement from combining the two signals instead motivates using draft-conditioned evidence specifically near the knowledge boundary.

\subsection{Routing-Matched Threshold Tuning Does Not Explain the Point-Estimate Gain}
\label{sec:probe_threshold_sweep}

Could \emph{Adaptive-TIR}'s gain come from {\emph{Probe-only}}'s default cutoff? We sweep
$\tau$ in $0.05$ increments and select, for each setting, the point whose
routing rate is closest to \emph{Adaptive-TIR}. Table~\ref{tab:probe_threshold_sweep}
reports the selected cutoff and the resulting accuracy gap. At closely matched routing rates (mean gap $0.68$ pp), \emph{Adaptive-TIR} is more accurate in 14 of 16 settings, ties once, and trails once by only $0.1$ pp, for a mean gain of $0.38$ pp. The selected cutoff varies from $0.25$ to $0.55$ across settings, yet changes accuracy from the fixed $\tau{=}0.5$ baseline by only $0.27$ pp on average. Thus dataset-specific threshold tuning mostly shifts \emph{Probe-only} along the same trade-off; it does not recover the gain from \emph{Adaptive-TIR}'s draft-conditioned second stage.

\begin{table}[t]
\centering
\small
\setlength{\tabcolsep}{3pt}
\begin{tabular}{@{}clccc@{\quad}ccc@{}}
\toprule
& & \multicolumn{3}{c}{Qwen3-8B}
& \multicolumn{3}{c}{Llama-3.1-8B} \\
\cmidrule(lr){3-5}\cmidrule(lr){6-8}
& Dataset & $\tau^\star$ & $|\Delta r|$ & $\Delta A$
         & $\tau^\star$ & $|\Delta r|$ & $\Delta A$ \\
\midrule
\multirow{4}{*}{\rotatebox[origin=c]{90}{\emph{QA}}}
 & NQ           & 0.40 & 0.1 & $+0.9$ & 0.45 & 1.2 & $+0.7$ \\
 & HotpotQA     & 0.40 & 0.3 & $+0.1$ & 0.45 & 1.0 & $+0.4$ \\
 & TriviaQA     & 0.40 & 1.0 & $+0.5$ & 0.40 & 1.2 & $+0.6$ \\
 & PopQA        & 0.45 & 1.1 & $+0.3$ & 0.45 & 1.5 & $+0.2$ \\
\midrule
\multirow{4}{*}{\rotatebox[origin=c]{90}{\emph{Math}}}
 & GSM8K        & 0.25 & 0.3 & $+0.1$ & 0.30 & 0.2 & $+0.7$ \\
 & MATH-500     & 0.40 & 0.2 & $-0.1$ & 0.50 & 0.6 & $+0.4$ \\
 & Minerva Math & 0.45 & 1.1 & $+0.5$ & 0.55 & 0.7 & $+0.2$ \\
 & GSM-Plus     & 0.25 & 0.0 & $\phantom{+}0.0$ & 0.40 & 0.4 & $+0.5$ \\
\midrule
\multicolumn{2}{@{}l}{Mean}
               &  --  & 0.51 & $+0.29$ &  --  & 0.85 & $+0.46$ \\
\bottomrule
\end{tabular}
\caption{{\emph{Probe-only}} threshold sweep matched to {\emph{Adaptive-TIR}} routing rates
across QA and math. $\tau^\star$ denotes the selected cutoff,
$|\Delta r|$ the residual routing-rate gap (pp), and
$\Delta A=A_{\mathrm{ATIR}}-A_{\mathrm{match}}$ the accuracy gap (pp).
Full results are reported {in} Appendix~\ref{app:band_thresholds}.}
\label{tab:probe_threshold_sweep}
\end{table}

\section{Efficiency and Practical Impact}
\subsection{\emph{Adaptive-TIR} Reduces Post-Verification Tool Overuse}
\label{sec:post_verification}

A direct form of tool overuse is invoking a tool after the model has already
exposed sufficient evidence for an answer. We quantify this behavior as
\emph{post-verification calls}: for QA, a search issued after the answer has
already appeared in the reasoning; for Math, a code execution issued after its
result value has already appeared. Table~\ref{tab:post_verification} compares
their share among all tool calls under \emph{TIR}, \emph{Probe-only}, and
\emph{Adaptive-TIR}. \emph{Adaptive-TIR} reduces the number of post-verification calls by
$44.2$--$92.7\%$ in all four settings, but the source of the reduction differs
by task. On QA, their share also falls by $5.4$--$11.1$ percentage points,
showing that the remaining searches are less dominated by attempts to verify
an answer that is already present. On Math, in contrast, the share changes by
only $-1.0$ and $+3.1$ points even as the raw count falls by $92.7\%$ and
$73.1\%$. Thus, the Math saving primarily comes from sharply reducing the
overall number of code executions, rather than from changing the conditional
composition of the executions that remain. Together, these results show that \emph{Adaptive-TIR}
suppresses a concrete form of tool overuse already present in {\emph{TIR}}: repeated
retrieval or code execution after sufficient evidence for the answer is
available.

\begin{table}[t]
\centering
\small
\setlength{\tabcolsep}{3.5pt}
\begin{tabular}{@{}lrrrrr@{}}
\toprule
& \multicolumn{4}{c}{Post-verification rate (\%)} & Calls \\
\cmidrule(lr){2-5}
Model / task & \emph{TIR} & \emph{Probe} & \emph{Adapt.} & $\Delta$ (pp) & cut (\%) \\
\midrule
Qwen3 / QA    & 40.4 & 31.5 & 29.3 & $-11.1$ & 44.2 \\
Llama3 / QA   & 20.8 & 15.9 & 15.4 & $-5.4$  & 56.6 \\
Qwen3 / Math  & 60.0 & 59.1 & 59.0 & $-1.0$  & 92.7 \\
Llama3 / Math & 22.7 & 26.1 & 25.8 & $+3.1$  & 73.1 \\
\bottomrule
\end{tabular}
\caption{Post-verification calls under {\emph{TIR}}, {\emph{Probe-only}}, and \emph{Adaptive-TIR}.
Rates are percentages of all tool calls; $\Delta$ is the \emph{Adaptive-TIR}--\emph{TIR}
rate difference (pp), and \emph{Calls cut} is the relative reduction in raw
count versus {\emph{TIR}}. Qwen3/Llama3 denote Qwen3-8B/Llama-3.1-8B.}
\label{tab:post_verification}
\end{table}

\subsection{Latency}
\label{sec:latency}
 
\begin{figure}[t]
\centering
\includegraphics[width=0.9\columnwidth]{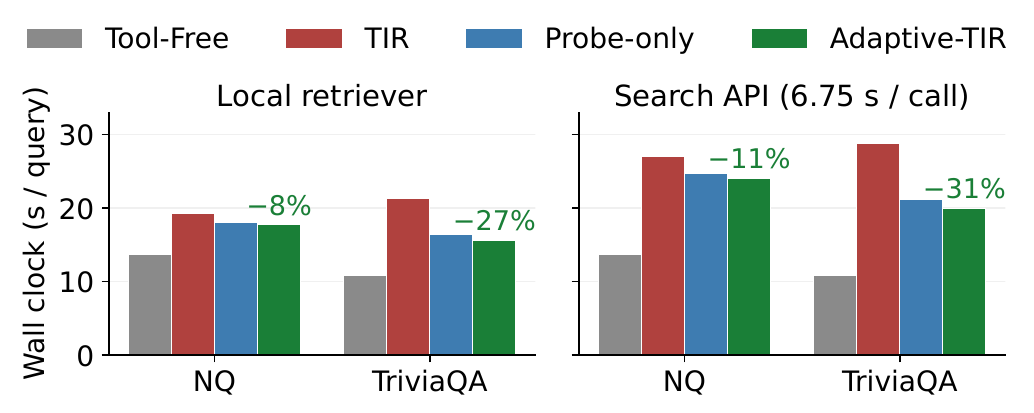}
\caption{Per-query wall-clock latency on Qwen3-8B. Left: end-to-end local
retrieval, including probe and short-draft overhead. Right: search-API
estimates using the measured mean latency of $6.75$\,s per realized call.
Percentages show reductions relative to \emph{TIR}.}
\label{fig:latency}
\end{figure}

We evaluate whether fewer tool calls reduce per-query latency on NQ and
TriviaQA under local dense-retriever and hosted search-API regimes
(Figure~\ref{fig:latency}).

Savings increase with both {\emph{Tool-Free}} coverage and tool-call cost.
With local retrieval, \emph{Adaptive-TIR} reduces latency by 27\% on TriviaQA
and 8\% on NQ; with the search API, the reductions grow to 31\% and
11\%, respectively. It remains faster than {\emph{Probe-only}} despite its short-draft
overhead, showing that selective invocation becomes more valuable as tools
become more expensive.

\begin{table}[t]
\centering
\small
\setlength{\tabcolsep}{3pt}
\begin{tabular}{@{}clcccc@{}}
\toprule
& & \multicolumn{4}{c}{Acc\,\%\,$\uparrow$ ~/~ $c$\,$\downarrow$} \\
\cmidrule(lr){3-6}
& Policy & NQ & HotpotQA & TriviaQA & PopQA \\
\midrule
\multirow{4}{*}{\rotatebox[origin=c]{90}{\emph{Qwen3}}}
 & FLARE    & 36.0/1.53 & 35.6/2.33 & 69.3/1.91 & 25.8/1.59 \\
 & DRAGIN   & 37.4/1.74 & 32.8/1.75 & 68.6/1.90 & 25.2/1.88 \\
 & \emph{Probe}    & 43.6/0.99 & \textbf{42.9}/1.78 & \textbf{75.6}/0.72 & 37.4/1.91 \\
 & \emph{Adaptive} & \textbf{44.1}/\textbf{0.93} & 42.7/\textbf{1.67} & 75.3/\textbf{0.62} & \textbf{37.5}/\textbf{1.84} \\
\midrule
\multirow{4}{*}{\rotatebox[origin=c]{90}{\emph{Llama3}}}
 & FLARE    & 41.8/1.33 & 36.1/2.39 & 68.4/1.59 & 31.7/1.39 \\
 & DRAGIN   & 44.1/1.85 & 35.1/1.89 & 74.4/2.13 & 33.3/2.37 \\
 & \emph{Probe}    & 45.3/0.92 & 38.1/1.77 & 75.7/0.71 & 33.8/1.06 \\
 & \emph{Adaptive} & \textbf{45.4}/\textbf{0.85} & \textbf{38.2}/\textbf{1.71} & \textbf{76.0}/\textbf{0.60} & \textbf{34.0}/\textbf{1.02} \\
\bottomrule
\end{tabular}
\caption{Comparison with training-free selective-invocation baselines on QA
benchmarks for Qwen3-8B (Qwen3) and Llama-3.1-8B (Llama3). Each cell reports
accuracy (\%) and executed tool calls per query ($c$). Probe and Adaptive
denote \emph{Probe-only} and \emph{Adaptive-TIR}, respectively. \emph{Tool-Free} and \emph{TIR} reference
values are given in Table~\ref{tab:main_results}. Operating points are selected
independently for each baseline and are therefore not exactly call-matched.
Bold indicates the better of \emph{Probe-only} and \emph{Adaptive-TIR}.}
\label{tab:external_baselines}
\end{table}

\subsection{Comparison with Existing Baselines}
\label{sec:external_baselines}

To evaluate the advantage of pre-generation probing, we compare \emph{Adaptive-TIR} against two representative training-free selective strategies on QA benchmarks: FLARE confidence triggering \citep{jiang2023flare} and DRAGIN attention triggering \citep{su2024dragin}. Table~\ref{tab:external_baselines} reports Accuracy and realized executed calls per query $c$; matched-budget comparisons are provided in {Appendix}~\ref{app:misc}.

\paragraph{Pre-Generation Probing vs.\ Generation-Time Triggers.}
Across all 8 model--dataset settings, \emph{Adaptive-TIR} is {$0.7$--$12.3$} points more accurate than the FLARE and DRAGIN baselines at their selected operating points. 
At {the closest attainable} tool-call budgets, \emph{Adaptive-TIR} retains higher accuracy, showing that its gains are not explained by unequal tool usage.
Generation-time triggers react to token-level uncertainty only after decoding begins, whereas \emph{Adaptive-TIR} dispatches outer-band queries before generation and confines its short-draft fallback to uncertain cases, avoiding unnecessary prefix computation on confident queries.

\section{Conclusion}

We studied tool overuse in tool-integrated reasoning as an efficiency problem {that is also associated with correctness failures.}
\emph{Adaptive-TIR} addresses this problem with a pre-generation knowledge probe and a three-band router that reserves a short draft ($\leq 80$ tokens) for uncertain queries. Across two 8B backbones, eight QA and math datasets, and retrieval and Python tools, \emph{Adaptive-TIR} matches or exceeds \emph{TIR} point-estimate accuracy in 13 of 16 settings while dispatching
$19.5$--$95.4\%$ fewer queries to the \emph{TIR} policy. It reduces the observed harmful-call rate from $16.6\%$ to $6.6\%$ and {estimated} latency by up to $31\%$. These results show that model-specific knowledge signals can support selective tool use by concentrating additional computation near the knowledge boundary.

\section*{Acknowledgments}
This work was supported by the Institute of Information \& Communications Technology Planning \& Evaluation (IITP) through a grant funded by the Korean government (MSIT) (No. RS-2026-25525363, AEGIS: Agentic Experts for Generative-AI Inspection Solution) and by the Korea Atomic Energy Research Institute (KAERI) (Grant No. KAERI-526140-26). We thank LG CNS for supporting dataset construction through a 2026 research collaboration. GPU resources were provided through the Advanced GPU Utilization Support Program.

\bibliography{aaai2027}

@inproceedings{schick2023toolformer,
  title={Toolformer: Language models can teach themselves to use tools},
  author={Schick, Timo and Dwivedi-Yu, Janvi and Dess{\`\i}, Roberto and Raileanu, Roberta and Lomeli, Maria and Hambro, Eric and Zettlemoyer, Luke and Cancedda, Nicola and Scialom, Thomas},
  booktitle={Advances in Neural Information Processing Systems},
  year={2023}
}

@inproceedings{yao2022react,
  title={{ReAct}: Synergizing reasoning and acting in language models},
  author={Yao, Shunyu and Zhao, Jeffrey and Yu, Dian and Du, Nan and Shafran, Izhak and Narasimhan, Karthik and Cao, Yuan},
  booktitle={International Conference on Learning Representations},
  year={2023}
}

@article{jin2025searchr1,
  title={Search-{R1}: Training {LLMs} to reason and leverage search engines with reinforcement learning},
  author={Jin, Bowen and Zeng, Hansi and Yue, Zhenrui and Yoon, Jinsung and Arik, Sercan O. and Wang, Dong and Zamani, Hamed and Han, Jiawei},
  journal={arXiv preprint arXiv:2503.09516},
  year={2025}
}

@inproceedings{shi2023large,
  title={Large language models can be easily distracted by irrelevant context},
  author={Shi, Freda and Chen, Xinyun and Misra, Kanishka and Scales, Nathan and Dohan, David and Chi, Ed and Sch{\"a}rli, Nathanael and Zhou, Denny},
  booktitle={International Conference on Machine Learning},
  year={2023}
}

@article{kadavath2022language,
  title={Language models (mostly) know what they know},
  author={Kadavath, Saurav and Conerly, Tom and Askell, Amanda and Henighan, Tom and Drain, Dawn and Perez, Ethan and Schiefer, Nicholas and Hatfield-Dodds, Zac and DasSarma, Nova and Tran-Johnson, Eli and others},
  journal={arXiv preprint arXiv:2207.05221},
  year={2022}
}

@inproceedings{burns2022discovering,
  title={Discovering latent knowledge in language models without supervision},
  author={Burns, Collin and Ye, Haotian and Klein, Dan and Steinhardt, Jacob},
  booktitle={International Conference on Learning Representations},
  year={2023}
}

@inproceedings{azaria2023internal,
  title={The internal state of an {LLM} knows when it's lying},
  author={Azaria, Amos and Mitchell, Tom},
  booktitle={Findings of the Association for Computational Linguistics: EMNLP},
  year={2023}
}

@article{paranjape2023art,
  title={{ART}: Automatic multi-step reasoning and tool-use for large language models},
  author={Paranjape, Bhargavi and Lundberg, Scott and Singh, Sameer and Hajishirzi, Hannaneh and Zettlemoyer, Luke and Ribeiro, Marco Tulio},
  journal={arXiv preprint arXiv:2303.09014},
  year={2023}
}

@inproceedings{tian2023just,
  title={Just ask for calibration: Strategies for eliciting calibrated confidence scores from language models fine-tuned with human feedback},
  author={Tian, Katherine and Mitchell, Eric and Zhou, Allan and Sharma, Archit and Rafailov, Rafael and Yao, Huaxiu and Finn, Chelsea and Manning, Christopher D.},
  booktitle={Conference on Empirical Methods in Natural Language Processing},
  year={2023}
}

@article{wang2022text,
  title={Text embeddings by weakly-supervised contrastive pre-training},
  author={Wang, Liang and Yang, Nan and Huang, Xiaolong and Jiao, Binxing and Yang, Linjun and Jiang, Daxin and Majumder, Rangan and Wei, Furu},
  journal={arXiv preprint arXiv:2212.03533},
  year={2022}
}

@inproceedings{gekhman2024does,
  title={Does Fine-Tuning {LLMs} on New Knowledge Encourage Hallucinations?},
  author={Gekhman, Zorik and Yona, Gal and Aharoni, Roee and Eyal, Matan and Feder, Amir and Reichart, Roi and Herzig, Jonathan},
  booktitle={Conference on Empirical Methods in Natural Language Processing},
  year={2024}
}

@inproceedings{baek2024probingrag,
  title={{Probing-RAG}: Self-probing to guide language models in selective document retrieval},
  author={Baek, Ingeol and Chang, Hwan and Kim, Byeongjeong and Lee, Jimin and Lee, Hwanhee},
  booktitle={Findings of the Association for Computational Linguistics: NAACL 2025},
  pages={3287--3304},
  year={2025}
}

@inproceedings{jeong2024adaptiverag,
  title={Adaptive-{RAG}: Learning to adapt retrieval-augmented large language models through question complexity},
  author={Jeong, Soyeong and Baek, Jinheon and Cho, Sukmin and Hwang, Sung Ju and Park, Jong C.},
  booktitle={Proceedings of NAACL-HLT},
  year={2024}
}

@inproceedings{zhang2025kbm,
  title={{KBM}: Delineating knowledge boundary for adaptive retrieval in large language models},
  author={Zhang, Zhen and Wang, Xinyu and Jiang, Yong and Qiao, Zile and Chen, Zhuo and Li, Guangyu and Mu, Feiteng and Hu, Mengting and Xie, Pengjun and Huang, Fei},
  booktitle={Findings of the Association for Computational Linguistics: EMNLP},
  year={2025}
}

@inproceedings{jiang2023flare,
  title={Active retrieval augmented generation},
  author={Jiang, Zhengbao and Xu, Frank F. and Gao, Luyu and Sun, Zhiqing and Liu, Qian and Dwivedi-Yu, Jane and Yang, Yiming and Callan, Jamie and Neubig, Graham},
  booktitle={Conference on Empirical Methods in Natural Language Processing},
  year={2023}
}

@inproceedings{mallen2023trust,
  title={When not to trust language models: Investigating effectiveness of parametric and non-parametric memories},
  author={Mallen, Alex and Asai, Akari and Zhong, Victor and Das, Rajarshi and Khashabi, Daniel and Hajishirzi, Hannaneh},
  booktitle={Proceedings of the 61st Annual Meeting of the Association for Computational Linguistics (Volume 1: Long Papers)},
  pages={9802--9822},
  year={2023}
}

@article{kossen2024sep,
  title={Semantic entropy probes: Robust and cheap hallucination detection in {LLMs}},
  author={Kossen, Jannik and Han, Jiatong and Razzak, Muhammed and Schut, Lisa and Malik, Shreshth and Gal, Yarin},
  journal={arXiv preprint arXiv:2406.15927},
  year={2024}
}

@inproceedings{orgad2024llms,
  title={{LLMs} know more than they show: On the intrinsic representation of {LLM} hallucinations},
  author={Orgad, Hadas and Toker, Michael and Gekhman, Zorik and Reichart, Roi and Szpektor, Idan and Kotek, Hadas and Belinkov, Yonatan},
  booktitle={The Thirteenth International Conference on Learning Representations},
  year={2025}
}

@inproceedings{li2025meco,
    title = "Adaptive Tool Use in Large Language Models with Meta-Cognition Trigger",
    author = "Li, Wenjun  and
      Li, Dexun  and
      Dong, Kuicai  and
      Zhang, Cong  and
      Zhang, Hao  and
      Liu, Weiwen  and
      Wang, Yasheng  and
      Tang, Ruiming  and
      Liu, Yong",
    editor = "Che, Wanxiang  and
      Nabende, Joyce  and
      Shutova, Ekaterina  and
      Pilehvar, Mohammad Taher",
    booktitle = "Proceedings of the 63rd Annual Meeting of the Association for Computational Linguistics (Volume 1: Long Papers)",
    month = jul,
    year = "2025",
    address = "Vienna, Austria",
    publisher = "Association for Computational Linguistics",
    url = "https://aclanthology.org/2025.acl-long.655/",
    doi = "10.18653/v1/2025.acl-long.655",
    pages = "13346--13370",
    ISBN = "979-8-89176-251-0"
}

@inproceedings{su2024dragin,
    title = "{DRAGIN}: Dynamic Retrieval Augmented Generation based on the Real-time Information Needs of Large Language Models",
    author = "Su, Weihang  and
      Tang, Yichen  and
      Ai, Qingyao  and
      Wu, Zhijing  and
      Liu, Yiqun",
    editor = "Ku, Lun-Wei  and
      Martins, Andre  and
      Srikumar, Vivek",
    booktitle = "Proceedings of the 62nd Annual Meeting of the Association for Computational Linguistics (Volume 1: Long Papers)",
    month = aug,
    year = "2024",
    address = "Bangkok, Thailand",
    publisher = "Association for Computational Linguistics",
    url = "https://aclanthology.org/2024.acl-long.702/",
    doi = "10.18653/v1/2024.acl-long.702",
    pages = "12991--13013"
}

@article{zeng2026tooloveruse,
  title={The Tool-Overuse Illusion: Why Does LLM Prefer External Tools over Internal Knowledge?},
  author={Zeng, Yirong and You, Shen and Liu, Yufei and Du, Qunyao and Ding, Xiao and Hou, Yutai and Wang, Yuxian and Ning, Wu and Song, Haonan and Tu, Dandan and others},
  journal={arXiv preprint arXiv:2604.19749},
  year={2026}
}

@inproceedings{ma2026trm,
  title={Empowering LLM tool invocation with tool-call reward model},
  author={Ma, Da and Yang, Ziyue and Xu, Hongshen and Fang, Haotian and Yu, Kai and Chen, Lu},
  booktitle={The Fourteenth International Conference on Learning Representations},
  year={2026}
}

@inproceedings{qian2025smart,
  title={SMART: Self-aware agent for tool overuse mitigation},
  author={Qian, Cheng and Acikgoz, Emre Can and Wang, Hongru and Chen, Xiusi and Sil, Avirup and Hakkani-Tur, Dilek and Tur, Gokhan and Ji, Heng},
  booktitle={Findings of the Association for Computational Linguistics: ACL 2025},
  pages={4604--4621},
  year={2025}
}

@inproceedings{ross2025when2call,
  title={When2Call: When (not) to call tools},
  author={Ross, Hayley and Mahabaleshwarkar, Ameya Sunil and Suhara, Yoshi},
  booktitle={Proceedings of the 2025 Conference of the Nations of the Americas Chapter of the Association for Computational Linguistics: Human Language Technologies (Volume 1: Long Papers)},
  pages={3391--3409},
  year={2025}
}

@article{wang2025acting,
  title={Acting less is reasoning more! {Teaching} model to act efficiently},
  author={Wang, Hongru and Qian, Cheng and Zhong, Wanjun and Chen, Xiusi and Qiu, Jiahao and Huang, Shijue and Jin, Bowen and Wang, Mengdi and Wong, Kam-Fai and Ji, Heng},
  journal={arXiv preprint arXiv:2504.14870},
  year={2025}
}

@inproceedings{xu2025alignment,
  title={Alignment for efficient tool calling of large language models},
  author={Xu, Hongshen and Wang, Zihan and Zhu, Zichen and Pan, Lei and Chen, Xingyu and Fan, Shuai and Chen, Lu and Yu, Kai},
  booktitle={Proceedings of the 2025 Conference on Empirical Methods in Natural Language Processing},
  pages={17787--17803},
  year={2025}
}

@article{xu2024reliability,
  title={Reducing tool hallucination via reliability alignment},
  author={Xu, Hongshen and Zhu, Zichen and Pan, Lei and Wang, Zihan and Zhu, Su and Ma, Da and Cao, Ruisheng and Chen, Lu and Yu, Kai},
  journal={arXiv preprint arXiv:2412.04141},
  year={2024}
}

@inproceedings{asai2024selfrag,
  title={{Self-RAG}: Learning to retrieve, generate, and critique through self-reflection},
  author={Asai, Akari and Wu, Zeqiu and Wang, Yizhong and Sil, Avi and Hajishirzi, Hannaneh},
  booktitle={International Conference on Learning Representations},
  volume={2024},
  pages={9112--9141},
  year={2024}
}

@article{feng2025retool,
  title={{ReTool}: Reinforcement learning for strategic tool use in {LLMs}},
  author={Feng, Jiazhan and Huang, Shijue and Qu, Xingwei and Zhang, Ge and Qin, Yujia and Zhong, Baoquan and Jiang, Chengquan and Chi, Jinxin and Zhong, Wanjun},
  journal={arXiv preprint arXiv:2504.11536},
  year={2025}
}

@article{xue2025simpletir,
  title={{SimpleTIR}: End-to-end reinforcement learning for multi-turn tool-integrated reasoning},
  author={Xue, Zhenghai and Zheng, Longtao and Liu, Qian and Li, Yingru and Zheng, Xiaosen and Ma, Zejun and An, Bo},
  journal={arXiv preprint arXiv:2509.02479},
  year={2025}
}

@inproceedings{longpre2021entity,
  title={Entity-based knowledge conflicts in question answering},
  author={Longpre, Shayne and Perisetla, Kartik and Chen, Anthony and Ramesh, Nikhil and DuBois, Chris and Singh, Sameer},
  booktitle={Proceedings of the 2021 Conference on Empirical Methods in Natural Language Processing},
  pages={7052--7063},
  year={2021}
}

@article{kwiatkowski2019natural,
  title={Natural questions: a benchmark for question answering research},
  author={Kwiatkowski, Tom and Palomaki, Jennimaria and Redfield, Olivia and Collins, Michael and Parikh, Ankur and Alberti, Chris and Epstein, Danielle and Polosukhin, Illia and Devlin, Jacob and Lee, Kenton and others},
  journal={Transactions of the Association for Computational Linguistics},
  volume={7},
  pages={453--466},
  year={2019},
  publisher={MIT Press One Rogers Street, Cambridge, MA 02142-1209, USA journals-info~…}
}

@inproceedings{yang2018hotpotqa,
  title={{HotpotQA}: A dataset for diverse, explainable multi-hop question answering},
  author={Yang, Zhilin and Qi, Peng and Zhang, Saizheng and Bengio, Yoshua and Cohen, William and Salakhutdinov, Ruslan and Manning, Christopher D},
  booktitle={Proceedings of the 2018 Conference on Empirical Methods in Natural Language Processing},
  pages={2369--2380},
  year={2018}
}

@inproceedings{joshi2017triviaqa,
  title={{TriviaQA}: A large scale distantly supervised challenge dataset for reading comprehension},
  author={Joshi, Mandar and Choi, Eunsol and Weld, Daniel S and Zettlemoyer, Luke},
  booktitle={Proceedings of the 55th Annual Meeting of the Association for Computational Linguistics (Volume 1: Long Papers)},
  pages={1601--1611},
  year={2017}
}

@article{cobbe2021training,
  title={Training verifiers to solve math word problems},
  author={Cobbe, Karl and Kosaraju, Vineet and Bavarian, Mohammad and Chen, Mark and Jun, Heewoo and Kaiser, Lukasz and Plappert, Matthias and Tworek, Jerry and Hilton, Jacob and Nakano, Reiichiro and others},
  journal={arXiv preprint arXiv:2110.14168},
  year={2021}
}

@inproceedings{lightman2024let,
  title={Let's verify step by step},
  author={Lightman, Hunter and Kosaraju, Vineet and Burda, Yuri and Edwards, Harrison and Baker, Bowen and Lee, Teddy and Leike, Jan and Schulman, John and Sutskever, Ilya and Cobbe, Karl},
  booktitle={International Conference on Learning Representations},
  volume={2024},
  pages={39578--39601},
  year={2024}
}

@inproceedings{hendrycks2021math,
 author = {Hendrycks, Dan and Burns, Collin and Kadavath, Saurav and Arora, Akul and Basart, Steven and Tang, Eric and Song, Dawn and Steinhardt, Jacob},
 booktitle = {Proceedings of the Neural Information Processing Systems Track on Datasets and Benchmarks},
 editor = {J. Vanschoren and S. Yeung},
 pages = {},
 title = {Measuring Mathematical Problem Solving With the MATH Dataset},
 url = {https://datasets-benchmarks-proceedings.neurips.cc/paper_files/paper/2021/file/be83ab3ecd0db773eb2dc1b0a17836a1-Paper-round2.pdf},
 volume = {1},
 year = {2021}
}

@article{lewkowycz2022solving,
  title={Solving quantitative reasoning problems with language models},
  author={Lewkowycz, Aitor and Andreassen, Anders and Dohan, David and Dyer, Ethan and Michalewski, Henryk and Ramasesh, Vinay and Slone, Ambrose and Anil, Cem and Schlag, Imanol and Gutman-Solo, Theo and others},
  journal={Advances in Neural Information Processing Systems},
  volume={35},
  pages={3843--3857},
  year={2022}
}

@inproceedings{li2024gsm,
  title={{GSM-Plus}: A comprehensive benchmark for evaluating the robustness of {LLMs} as mathematical problem solvers},
  author={Li, Qintong and Cui, Leyang and Zhao, Xueliang and Kong, Lingpeng and Bi, Wei},
  booktitle={Proceedings of the 62nd Annual Meeting of the Association for Computational Linguistics (Volume 1: Long Papers)},
  pages={2961--2984},
  year={2024}
}

@article{cheng2026modeladaptive,
  title={Model-Adaptive Tool Necessity Reveals the Knowing-Doing Gap in LLM Tool Use},
  author={Cheng, Yize and Fan, Chenrui and JafariRaviz, Mahdi and Rezaei, Keivan and Feizi, Soheil},
  journal={arXiv preprint arXiv:2605.14038},
  year={2026}
}

@article{sun2026llm,
  title={LLM Agents Already Know When to Call Tools--Even Without Reasoning},
  author={Sun, Chung-En and Liu, Linbo and Yan, Ge and Wang, Zimo and Weng, Tsui-Wei},
  journal={arXiv preprint arXiv:2605.09252},
  year={2026}
}

@inproceedings{choi2026mentor,
    title = "{MENTOR: Reinforcement Learning via Flexible Teacher-Optimized Rewards for Tool-Use Distillation}",
    author = "Choi, ChangSu  and
      Song, Hoyun  and
      Kim, Dongyeon  and
      Cho, Minkyung  and
      Jung, WooHyeon  and
      Park, SunJin  and
      Bae, NohHyeob  and
      Yu, Seona  and
      Lim, KyungTae",
    booktitle = "Proceedings of the 2026 Conference on Empirical Methods in Natural Language Processing",
    month = oct,
    year = "2026",
    address = "Budapest, Hungary",
    publisher = "Association for Computational Linguistics",
    url = "https://aclanthology.org/2026.emnlp-main.1286/",
    doi = "10.18653/2026.emnlp-main.1286",
    pages = "29289--29319",
}

\providecommand{\tbd}[1]{\textbf{[TBD: #1]}}
\providecommand{\phold}[1]{\textbf{[PLACEHOLDER: #1]}}
\providecommand{\HarmBefore}{7.1\%}

\clearpage
\appendix

\twocolumn[%
  \begin{center}
  {\Large\bf Technical Appendix}
  \par\vspace{6pt}
  {\large Adaptive-TIR: Mitigating Tool Overuse in Tool-Integrated
  Reasoning through Latent Knowledge Probing}
  \end{center}
  \vspace{1.5em}
]

\section{Paired-Rollout Protocol and Tool-Overuse Taxonomy}
\label{app:anatomy}

\subsection{Data and Rollout Protocol}
\label{app:anatomy-protocol}

Every measurement that compares tool use against its absence is paired at
the question level. For each question we run both policies over the same
item file and record the two outcomes together, so a question contributes
one \emph{Tool-Free} outcome and one \emph{TIR} outcome to every
comparison; no question enters one condition without the other. Repeating
this $K$ times per question yields two empirical pass rates,
\begin{equation*}
p_0(q)=\frac{1}{K}\sum_{j=1}^{K}\mathbf{1}\!\left[\text{run } j \text{ correct \emph{Tool-Free}}\right],
\end{equation*}
with $p_1(q)$ defined analogously under \emph{TIR},
and the binary supervision target $\mathrm{knows}(q)=\mathbf{1}[p_0(q)>0.5]$
used for the knowledge probe. The rollout budgets $K$ per domain are given in
Appendix~\ref{app:setup-data}, and the decoding settings
in Appendix~\ref{app:prompts}. The $0.5$ threshold here constructs training
labels only; it is not a routing threshold.

\subsection{Formal Definitions and Estimators}
\label{app:anatomy-defs}

Let $\mathrm{inv}_j(q)\in\{0,1\}$ indicate that the \emph{TIR} trajectory
for question $q$ in run $j$ issued at least one tool call, and let
$\mathcal{C}_j$ be the set of questions whose \emph{Tool-Free} answer in
run $j$ is correct. Because each question is answered several times, we
evaluate every run separately against that run's own $\mathcal{C}_j$ and
then average over runs, rather than conditioning on the thresholded label
$\mathrm{knows}(q)$. Both rates below therefore share the denominator
$|\mathcal{C}_j|$, and harmful calls are a subset of over-calls.

\begin{itemize}\itemsep2pt
\item \textbf{Over-call rate.}
$\mathbb{E}_j\!\left[\,\left|\{q\in\mathcal{C}_j:\mathrm{inv}_j(q)=1\}\right|
/\left|\mathcal{C}_j\right|\,\right]$: tool use on questions the model
already answered correctly unaided in that same run.
\item \textbf{Harm rate.} The same average restricted to
$q\in\mathcal{C}_j$ with $\mathrm{inv}_j(q)=1$ whose \emph{TIR} answer in
run $j$ is incorrect: an observed correct-to-incorrect flip.
\item \textbf{Missed call.} A question with $\mathrm{inv}_j(q)=0$ and
$p_1(q)>p_0(q)$: the tool was skipped where it would have helped.
\item \textbf{Implicit skip.} A \emph{TIR}-prompted trajectory that makes no
call at all, i.e.\ $\mathrm{inv}_j(q)=0$ under a policy that dispatched $q$
to \emph{TIR}.
\end{itemize}

Three quantities must be kept apart. The \emph{routing rate} $r$ is the
fraction of questions the router dispatches to \emph{TIR}; the
\emph{invocation rate} is the fraction on which a call is actually issued;
and $c$ is the mean number of executed calls per question. These differ
because dispatching a question to \emph{TIR} does not force a call---the
model may skip it implicitly---and because one trajectory may issue several
calls. Table~\ref{tab:main_results} reports $r$ and $c$, whose ratio
therefore reflects both effects.

\section{Experimental Setup and Reproducibility}
\label{app:experimental_details}

\subsection{Models, Datasets, and Splits}
\label{app:setup-data}

\paragraph{Backbones.}
All experiments use two instruction-tuned 8B backbones from different model
families, Qwen3-8B and Llama-3.1-8B-Instruct. Both remain frozen throughout:
the knowledge probe and the second-stage classifier are trained on top of a
fixed model, and every policy in Table~\ref{tab:main_results} differs only in
when the external tool is invoked. We deliberately pair a backbone whose
parametric mathematical ability already exceeds its tool-augmented accuracy
(Qwen3-8B) with one that depends heavily on code execution (Llama-3.1-8B),
so that a routing policy cannot succeed by encoding a fixed per-dataset
preference. We record the released checkpoints we used
(\texttt{b968826d} and \texttt{0e9e39f2}) so that the reported numbers remain
identifiable under future updates.

Supervision for the probe comes from empirical tool-free pass rates over $K$
sampled rollouts (Appendix~\ref{app:probe}). We use $K=128$ on QA and $K=32$ on
mathematics, for both backbones.

\paragraph{Data sources and preprocessing.}
We do not use the original dataset releases directly. For the four
open-domain QA benchmarks we use the FlashRAG preprocessed release, which
fixes three things that a bare dataset name leaves ambiguous. First, it fixes
the split: the ``NQ test'' set of $3{,}610$ questions is the open-domain
retrieval split conventionally used in this literature rather than any split
distributed with the original Natural Questions corpus, and ``HotpotQA dev''
refers to the $7{,}405$-question full-wiki development split. Second, it
normalizes all datasets to a common
\texttt{\{id, question, golden\_answers\}} schema. Third, and most
consequentially for us, it fixes the gold answer alias lists---a single
TriviaQA question may carry more than ten surface forms of the same
entity---which directly determine the denominator of the strict Exact Match
score. The four mathematical benchmarks
are used in their standard released form.

\paragraph{Splits, sample sizes, and leakage.}
Table~\ref{tab:app_datasets} lists every split we touch. Both backbones are
evaluated on byte-identical item files, so all cross-model comparisons in
Section~\ref{sec:mainresults} are paired at the question level.

Supervision is confined to training splits. The knowledge probe and the
second-stage classifier for QA are fit on $20{,}000$ questions drawn from the
NQ and HotpotQA training splits; their mathematical counterparts are fit on
$5{,}000$ questions drawn from the GSM8K and MATH training splits. The band
thresholds $(\tau_{\mathrm{low}}, \tau_{\mathrm{high}}) = (0.2, 0.7)$ are
likewise selected once on training data and then held fixed across all eight
evaluation sets and both backbones; they are never re-tuned per dataset.
Consequently TriviaQA, PopQA, Minerva Math, and GSM-Plus are encountered for
the first time at evaluation. MATH-500 warrants an explicit note: its $500$
problems are drawn from the MATH \emph{test} split and are therefore disjoint
from the $2{,}500$ MATH training problems used to fit the probe, so training
on MATH does not compromise the MATH-500 evaluation.

Two evaluation sets are subsampled rather than used in full. PopQA is
subsampled with \emph{stratification by entity popularity}: we draw $600$
questions from each of five popularity quintiles, for $3{,}000$ in total.
This rebalances the benchmark relative to its native distribution, which is
dominated by low-popularity entities, and absolute PopQA accuracies reported
here should therefore not be compared directly against numbers computed on
the full release. TriviaQA is a uniform random sample of $2{,}835$ questions
from the validation split, with no stratification. All remaining evaluation
sets are used in their entirety.

\begin{table}[t]
\centering
\resizebox{\columnwidth}{!}{%
\setlength{\tabcolsep}{4pt}
\begin{tabular}{lllr l}
\toprule
Dataset & Domain & Split & $N$ & Role \\
\midrule
NQ            & QA   & train      & $10{,}000$ & Probe / cascade training \\
HotpotQA      & QA   & train      & $10{,}000$ & Probe / cascade training \\
GSM8K         & Math & train      & $2{,}500$  & Probe / cascade training \\
MATH          & Math & train      & $2{,}500$  & Probe / cascade training \\
\midrule
NQ            & QA   & test       & $3{,}610$  & In-domain evaluation \\
HotpotQA      & QA   & dev        & $7{,}405$  & In-domain evaluation \\
GSM8K         & Math & test       & $1{,}319$  & In-domain evaluation \\
MATH-500      & Math & test       & $500$      & In-domain evaluation \\
\midrule
TriviaQA      & QA   & validation & $2{,}835$  & Zero-shot evaluation \\
PopQA         & QA   & test       & $3{,}000$  & Zero-shot evaluation \\
Minerva Math  & Math & test       & $272$      & Zero-shot evaluation \\
GSM-Plus      & Math & testmini   & $1{,}000$  & Zero-shot evaluation \\
\bottomrule
\end{tabular}}
\caption{Splits used in all experiments. Both backbones see identical item
files, so $N$ is shared. Training splits supply probe and second-stage
classifier supervision only; the four zero-shot sets are never seen during
training or threshold selection. TriviaQA and PopQA are subsampled (uniformly
and popularity-stratified, respectively); all other rows use the split in
full.}
\label{tab:app_datasets}
\end{table}

\subsection{Retrieval and Code-Execution Environments}
\label{app:setup-tools}

\paragraph{Dense retrieval.}
The search tool retrieves over the Wikipedia 2018 dump segmented into
100-word passages. Queries and passages are encoded by E5-base-v2
\citep{wang2022text} ($768$-d, average pooling, queries truncated at $256$
tokens); passage embeddings are stored in a FAISS inverted-file index
searched under inner product with \texttt{nprobe}${=}16$. One call returns
the top $5$ passages, concatenated as a single tool response. A single
server process holds one model and one index instance and serializes
requests, so every policy queries an identical index state.

\paragraph{Code execution.}
The Python tool runs model-emitted code in a fresh subprocess under a
$5$-second timeout and returns its standard output, truncated to $400$
characters. A prelude pre-imports \texttt{numpy}, \texttt{math}, and
\texttt{sympy} with symbols $x,y,z$, and a trailing bare expression is
printed, matching notebook semantics. For Qwen3-8B mathematics, whose tool
description advertises a stateful sandbox, calls within a trajectory are
executed as a session: previously successful blocks are replayed with
output suppressed before the new block.

Both tools are held fixed across policies; \emph{Tool-Free}, \emph{TIR},
\emph{Probe-only}, and \emph{Adaptive-TIR} differ only in how often the tool is
invoked.

\subsection{Prompts, Tool Schemas, and Decoding}
\label{app:prompts}

\paragraph{Prompts and tool declaration.}
Qwen3-8B receives the tool through the chat template's tool argument and
calls it in the Hermes \texttt{<tool\_call>}/\texttt{<tool\_response>}
format; Llama-3.1-8B receives it in the system message under an
\texttt{Environment: ipython} preamble, the configuration under which it
keeps reasoning before calling. Within a backbone and domain the
\emph{Tool-Free} and \emph{TIR} prompts differ only by the sentences
granting tool access. The \emph{TIR} system prompts are:

\begin{itemize}\itemsep2pt
\item \emph{Qwen3-8B, QA.} ``Answer the given question. When you find you
lack some knowledge, call the search function to retrieve relevant
passages. You can search as many times as you want. Once you have enough
knowledge, provide the final answer inside \texttt{<answer>} and
\texttt{</answer>}, without detailed illustrations.''
\item \emph{Qwen3-8B, Math.} ``You are a math assistant. Solve the problem
step by step, then write the final answer inside \verb|\boxed{...}|.''
\item \emph{Llama-3.1-8B, QA.} ``You are a helpful assistant. Answer the
question. Think step by step. Whenever you lack knowledge, search Wikipedia
by emitting a single line
\texttt{\{"name": "search", "parameters": \{"query": "your query"\}\}} and
the top passages will be returned to you. You can search multiple times.
You MUST always finish by giving your final answer inside
\texttt{<answer>} and \texttt{</answer>} tags.''
\item \emph{Llama-3.1-8B, Math.} ``You are a math assistant with access to
a Python interpreter. Solve the problem step by step. When a calculation is
useful, write and run Python code; its output will be returned to you. You
MUST finish by writing the final answer inside \verb|\boxed{...}|.''
\end{itemize}

The \emph{Tool-Free} prompts are these with the tool sentences removed.
Qwen3-8B mathematics is the tightest case: its two conditions are
textually identical and differ only by the presence of the declaration.

\paragraph{Decoding and round structure.}
Table~\ref{tab:app_decoding} lists all decoding settings. A trajectory
proceeds in rounds: the model generates until it emits a tool call, emits
the answer delimiter, or exhausts the round budget; a call is executed, its
result appended, and generation resumes.
{Sampling is left unseeded, so that the replicas drawn for each query are independent.}

\begin{table}[t]
\centering
\resizebox{\columnwidth}{!}{%
\setlength{\tabcolsep}{4pt}
\begin{tabular}{llcccccc}
\toprule
Backbone & Domain & Think & $T$ & top-$p$ & top-$k$ & Round & Ctx. \\
\midrule
Qwen3-8B     & QA   & yes & 0.7 & 0.95 & --- & 2048 & 16384 \\
Qwen3-8B     & Math & yes & 0.7 & 0.95 & 20  & {2048} & {16384} \\
Llama-3.1-8B & QA   & {CoT} & 0.7 & 0.95 & --- & 2048 & 16384 \\
Llama-3.1-8B & Math & {CoT} & 0.7 & 0.95 & --- & 2048 & 8192 \\
\bottomrule
\end{tabular}}
\caption{Decoding settings. \emph{Round} is the token budget of the first
generation round; QA continuation rounds use $1024$ tokens and cap at six
rounds, while Qwen3-8B mathematics uses the same budget every round and caps
at five. \emph{Ctx.} is the context limit. Qwen3-8B mathematics uses the
officially recommended thinking-mode parameters, which additionally set a
presence penalty of $1.0$; all other cells use no presence penalty and no
top-$k$ truncation. Every policy in Table~\ref{tab:main_results} shares the
row for its backbone and domain.}
\label{tab:app_decoding}
\end{table}

\paragraph{Probe input.}
The hidden state fed to the knowledge probe does not come from these
prompts. It is taken from a minimal chat template containing the bare
question as the only user message, with no system prompt, no tool schema,
and thinking disabled (Appendix~\ref{app:probe-extraction}). The routing
decision is therefore made on a representation of the question rather than
of the policy that will answer it, which lets one probe serve both
execution policies.

\subsection{Hardware, Software, and Seeds}
\label{app:compute}

All generation runs on one node with four NVIDIA H200 GPUs, served by vLLM
0.7.3 in \texttt{bfloat16}, with PyTorch 2.5.1, Transformers 4.57.6, FAISS
1.13.2, and scikit-learn 1.8.0.

Randomness enters only through sampling, and we never seed it: label runs
that draw $K>1$ generations per query would otherwise return $K$ identical
replicas and collapse the pass rate, and the repeated evaluation runs would
otherwise be copies of one another. The probe and the second-stage classifier
are deterministic given the label files. Each cell of
Table~\ref{tab:main_results} is evaluated ten times, and the resulting
variability is quantified in Appendix~\ref{app:stats}.

\subsection{Statistical Protocol}
\label{app:stats}

Every cell of Table~\ref{tab:main_results} is repeated ten times. Repetitions
are left unseeded, so they are independent draws from the model's generation
distribution, and the question set is held fixed, which makes each repetition
a paired observation: the same questions answered again under the same
policy. We therefore report confidence intervals on \emph{differences between
policies} rather than on the accuracy of any single policy. Two intervals
that overlap can still correspond to a difference that is reliably nonzero,
and it is the difference that every claim in Section~\ref{sec:mainresults}
concerns. These intervals cover variation from generation only; they do not
cover the uncertainty that comes from having drawn one evaluation set rather
than another, and they are not corrected for testing sixteen settings.

\begin{table}[t]
\centering
\scriptsize
\setlength{\tabcolsep}{2.5pt}
\begin{tabular}{@{}llcc@{}}
\toprule
& & \multicolumn{2}{c}{$\Delta$ Accuracy (pp) with $95\%$ CI} \\
\cmidrule(lr){3-4}
Backbone & Dataset & vs.\ \emph{TIR} & vs.\ {\emph{Probe-only}} \\
\midrule
\multirow{8}{*}{\rotatebox[origin=c]{90}{Qwen3-8B}}
 & NQ           & $+1.05$\,{\tiny[+0.57,\,+1.54]} & $+0.45$\,{\tiny[+0.19,\,+0.72]} \\
 & HotpotQA     & $-0.50$\,{\tiny[-0.87,\,-0.15]} & $-0.17$\,{\tiny[-0.35,\,\phantom{+}0.00]} \\
 & TriviaQA     & $+0.64$\,{\tiny[+0.02,\,+1.26]} & $-0.27$\,{\tiny[-0.58,\,+0.04]} \\
 & PopQA        & $-0.32$\,{\tiny[-0.70,\,+0.08]} & $+0.14$\,{\tiny[-0.11,\,+0.38]} \\
\cmidrule(lr){2-4}
 & GSM8K        & $+1.50$\,{\tiny[+1.08,\,+1.92]} & $+0.20$\,{\tiny[+0.12,\,+0.27]} \\
 & MATH-500     & $+1.70$\,{\tiny[+0.50,\,+3.01]} & $+0.05$\,{\tiny[-0.40,\,+0.44]} \\
 & Minerva Math & $+0.81$\,{\tiny[-0.19,\,+1.85]} & $+0.40$\,{\tiny[+0.10,\,+0.86]} \\
 & GSM-Plus     & $+1.29$\,{\tiny[+0.40,\,+2.18]} & $+0.13$\,{\tiny[+0.03,\,+0.27]} \\
\midrule
\multirow{8}{*}{\rotatebox[origin=c]{90}{Llama-3.1-8B}}
 & NQ           & $+0.29$\,{\tiny[-0.55,\,+1.06]} & $+0.02$\,{\tiny[-0.24,\,+0.37]} \\
 & HotpotQA     & $+1.19$\,{\tiny[+0.70,\,+1.71]} & $+0.09$\,{\tiny[-0.06,\,+0.26]} \\
 & TriviaQA     & $+0.90$\,{\tiny[-0.06,\,+1.84]} & $+0.30$\,{\tiny[-0.07,\,+0.68]} \\
 & PopQA        & $+0.81$\,{\tiny[+0.08,\,+1.53]} & $+0.24$\,{\tiny[-0.02,\,+0.50]} \\
\cmidrule(lr){2-4}
 & GSM8K        & $+1.79$\,{\tiny[+0.74,\,+2.74]} & $+0.15$\,{\tiny[-0.06,\,+0.34]} \\
 & MATH-500     & $+0.35$\,{\tiny[-1.70,\,+2.39]} & $+0.44$\,{\tiny[+0.20,\,+0.74]} \\
 & Minerva Math & $-1.59$\,{\tiny[-3.78,\,+0.50]} & $+0.31$\,{\tiny[+0.03,\,+0.54]} \\
 & GSM-Plus     & $+1.28$\,{\tiny[+0.59,\,{+1.86}]} & $+0.23$\,{\tiny[-0.11,\,+0.51]} \\
\bottomrule
\end{tabular}
\caption{Accuracy differences over ten repetitions, with $95\%$ confidence
intervals. A positive value favors \emph{Adaptive-TIR}. Intervals that
exclude zero indicate a difference that is consistent across repetitions;
against \emph{TIR} this holds for nine settings in favor and one against,
and against \emph{Probe-only} for six settings in favor and none against.}
\label{tab:acc_ci}
\end{table}

\begin{table*}[t]
\centering
\small
\setlength{\tabcolsep}{4pt}
\begin{tabular}{@{}llcccc@{}}
\toprule
& & \multicolumn{2}{c}{$\Delta$ Over-call (pp)} & \multicolumn{2}{c}{$\Delta$ Harm (pp)} \\
\cmidrule(lr){3-4}\cmidrule(lr){5-6}
Backbone & Dataset & vs.\ \emph{TIR} & vs.\ {\emph{Probe-only}} & vs.\ \emph{TIR} & vs.\ {\emph{Probe-only}} \\
\midrule
\multirow{8}{*}{\rotatebox[origin=c]{90}{Qwen3-8B}}
 & NQ           & $34.22$\,{\tiny[32.14,\,36.26]} & $7.67$\,{\tiny[6.43,\,8.97]}  & $8.94$\,{\tiny[8.13,\,9.75]} & $2.02$\,{\tiny[1.58,\,2.47]} \\
 & HotpotQA     & $47.15$\,{\tiny[45.53,\,48.72]} & $6.04$\,{\tiny[5.18,\,6.96]}  & $7.37$\,{\tiny[6.58,\,8.16]} & $1.37$\,{\tiny[1.03,\,1.71]} \\
 & TriviaQA     & $47.31$\,{\tiny[45.63,\,48.96]} & $7.16$\,{\tiny[6.21,\,8.14]}  & $5.91$\,{\tiny[5.42,\,6.39]} & $1.12$\,{\tiny[0.92,\,1.33]} \\
 & PopQA        & $39.81$\,{\tiny[37.15,\,42.52]} & $9.50$\,{\tiny[7.87,\,11.34]} & $5.31$\,{\tiny[4.55,\,6.17]} & $1.84$\,{\tiny[1.38,\,2.35]} \\
\cmidrule(lr){2-6}
 & GSM8K        & $52.43$\,{\tiny[50.32,\,54.62]} & $1.52$\,{\tiny[0.85,\,2.20]}  & $1.47$\,{\tiny[1.16,\,1.80]} & $0.20$\,{\tiny[0.13,\,0.27]} \\
 & MATH-500     & $32.64$\,{\tiny[29.66,\,35.56]} & $0.13$\,{\tiny[-0.53,\,0.71]} & $0.86$\,{\tiny[0.43,\,1.35]} & $0.10$\,{\tiny[0.07,\,0.13]} \\
 & Minerva Math & $27.06$\,{\tiny[20.14,\,34.35]} & $1.41$\,{\tiny[0.20,\,3.64]}  & $1.10$\,{\tiny[-0.56,\,3.05]} & $0.27$\,{\tiny[0.01,\,0.38]} \\
 & GSM-Plus     & $59.65$\,{\tiny[56.99,\,62.18]} & $2.25$\,{\tiny[1.46,\,3.11]}  & $2.72$\,{\tiny[2.09,\,3.43]} & $0.37$\,{\tiny[0.27,\,0.50]} \\
\midrule
\multirow{8}{*}{\rotatebox[origin=c]{90}{Llama-3.1-8B}}
 & NQ           & $67.27$\,{\tiny[65.21,\,69.32]} & $5.61$\,{\tiny[4.50,\,6.78]} & $16.85$\,{\tiny[15.65,\,18.07]} & $1.21$\,{\tiny[0.80,\,1.68]} \\
 & HotpotQA     & $68.44$\,{\tiny[66.83,\,70.04]} & $4.40$\,{\tiny[3.61,\,5.18]} & $19.19$\,{\tiny[18.04,\,20.33]} & $1.24$\,{\tiny[0.83,\,1.64]} \\
 & TriviaQA     & $84.08$\,{\tiny[82.59,\,85.56]} & $5.69$\,{\tiny[4.74,\,6.66]} & $10.03$\,{\tiny[9.12,\,11.00]} & $1.32$\,{\tiny[0.92,\,1.73]} \\
 & PopQA        & $65.07$\,{\tiny[62.54,\,67.42]} & $3.23$\,{\tiny[2.16,\,4.31]} & $14.91$\,{\tiny[13.43,\,16.39]} & $0.83$\,{\tiny[0.27,\,1.46]} \\
\cmidrule(lr){2-6}
 & GSM8K        & $67.49$\,{\tiny[65.93,\,68.90]} & $1.67$\,{\tiny[1.02,\,2.36]} & $6.44$\,{\tiny[5.80,\,7.15]}   & $0.28$\,{\tiny[0.13,\,0.44]} \\
 & MATH-500     & $75.37$\,{\tiny[71.62,\,78.93]} & $2.05$\,{\tiny[0.55,\,3.81]} & $22.66$\,{\tiny[19.91,\,25.51]} & $0.42$\,{\tiny[0.04,\,0.93]} \\
 & Minerva Math & $47.26$\,{\tiny[38.13,\,56.52]} & $2.27$\,{\tiny[0.06,\,4.81]} & $25.51$\,{\tiny[20.96,\,30.51]} & $1.24$\,{\tiny[0.04,\,1.95]} \\
 & GSM-Plus     & $68.96$\,{\tiny[66.52,\,71.35]} & $2.22$\,{\tiny[1.10,\,3.46]} & $10.73$\,{\tiny[9.47,\,11.98]} & $0.46$\,{\tiny[0.13,\,0.79]} \\
\bottomrule
\end{tabular}
\caption{Reductions in over-calls and in harmful calls over ten repetitions,
with $95\%$ confidence intervals. A positive value means
\emph{Adaptive-TIR} makes fewer such calls than the comparison policy.
Against \emph{TIR}, every over-call interval and all but one harm interval
exclude zero; against \emph{Probe-only} the same holds for all but one over-call
interval and for every harm interval.}
\label{tab:overharm_ci}
\end{table*}

Table~\ref{tab:acc_ci} tells two different stories for the two comparisons.
Against \emph{TIR}, \emph{Adaptive-TIR} is reliably more accurate in nine of
the sixteen settings and reliably less accurate in one, Qwen3-8B on HotpotQA
($-0.50$ points). This sharpens the main text: of the three cells whose point
estimates fall below \emph{TIR}, only that one is distinguishable from zero.
In particular the largest apparent loss, Llama-3.1-8B on Minerva Math, has an
interval of $[-3.78,+0.50]$ and is not distinguishable from no difference at
all.

Against {\emph{Probe-only}} the picture is deliberately different. \emph{Adaptive-TIR}
is reliably more accurate in six settings and reliably less accurate in
\emph{none}, with the remaining ten indistinguishable. Since
\emph{Adaptive-TIR} also routes fewer queries to \emph{TIR} than {\emph{Probe-only}}
in fifteen of sixteen settings, this is the intended result rather than a
weak one: the second stage buys a lower routing rate without paying for it in
accuracy.

The two overuse metrics behave the opposite way, and that contrast is the
point. Table~\ref{tab:overharm_ci} shows that the reductions in over-calls
and in harmful calls are large and consistent: against \emph{TIR} every
over-call interval excludes zero, as does every harm interval but one
(Qwen3-8B on Minerva Math, where harmful calls are rare to begin with).
Against {\emph{Probe-only}} the second stage still removes harmful calls reliably in
all sixteen settings, and over-calls in all but one. Read together with the
accuracy intervals, the three metrics say the same thing from different
directions: \emph{Adaptive-TIR} removes tool calls that were not helping,
including the ones that were actively hurting, and the accuracy that survives
this removal is at worst indistinguishable from what the always-tool policy
achieves.

\section{Knowledge Probe}
\label{app:probe}

\subsection{Hidden-State Extraction}
\label{app:probe-extraction}

The probe input is a bare question. We render it with the backbone's chat
template as the only user message, with no instruction, no system message of
ours, and no tool schema, and append the generation prompt; for Qwen3
backbones thinking is disabled. The rule is identical across backbones, so
the rendered strings differ while the content does not: each is the question
placed at the point where the model is about to begin answering.

From this input we take a single forward pass with no generation and read
one vector: the hidden state at the last prompt token from the output of
layer $\ell$. There is no pooling over positions and no aggregation over
layers.

The same prompt and the same position are used when the probe is trained and
when it routes, and the second stage reuses the resulting score without
recomputing it (Appendix~\ref{app:cascade-features}). Note that this
extraction prompt is deliberately not the prompt that produced the
supervision: the pass rates come from instruction-bearing generation prompts
(Appendix~\ref{app:prompts}), whereas the probe sees only the question. That
the former is predictable from the latter is the claim the probe tests.

\subsection{Layer Selection}
\label{app:probe-layer}

\begin{figure}[t]
\centering
\includegraphics[width=\columnwidth]{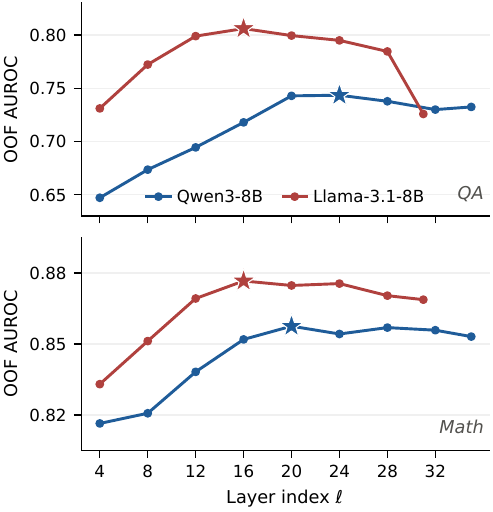}
\caption{Probe quality by layer, selected without touching evaluation data.
Each point is a train-only $5$-fold out-of-fold AUROC with the
regularization strength chosen per layer. Stars mark the deployed layer,
which is the out-of-fold maximum in all four settings.}
\label{fig:layer_scan}
\end{figure}

The layer $\ell$ is chosen once per backbone and domain, and never from
evaluation data. For each candidate layer we fit the probe on the training
split alone and score it by $5$-fold out-of-fold AUROC, sweeping the
regularization strength over $\{10^{-4},10^{-3},10^{-2},10^{-1},1\}$ within
each layer and keeping the best. Held-out folds of the training split are
thus the only validation signal; the evaluation sets play no part in the
choice. Because the label base rates differ between the two domains, AUROC
levels should be compared within a panel of Figure~\ref{fig:layer_scan}
rather than across them.

The resulting profiles share a shape: quality climbs through the early
layers, peaks in the middle-to-late region, and falls off at the last layer,
where the representation has specialized toward next-token prediction. The
deployed layer is the out-of-fold maximum in every setting---$\ell=24$ and
$20$ for Qwen3-8B on QA and mathematics, and $\ell=16$ for Llama-3.1-8B on
both. The peaks are broad rather than sharp: on Qwen3-8B the runner-up
trails by only $0.0006$ AUROC in both domains, so the choice within the
plateau is not a sensitive one, and no tuning of $\ell$ beyond this single
sweep was performed.

\subsection{Training Configuration}
\label{app:probe-training}

The probe is an $L_2$-regularized logistic regression fit with the
\textsc{lbfgs} solver on standardized features: each hidden-state dimension
is centered and scaled using statistics computed on the training split
alone. Class weights are balanced, so the two domains' differing base rates
do not shift the decision boundary by themselves. The regularization
strength is chosen as described in Appendix~\ref{app:probe-layer}, and the
targets are the binarized pass rates of Appendix~\ref{app:anatomy-protocol}.

\subsection{Label Budget and Pass-Rate Calibration}\label{app:calibration} \paragraph{Question-disjoint protocol.} We pool the $20{,}000$ NQ and HotpotQA training questions and use one fixed question-level split (seed 12345) that holds out $20\%$ of them for evaluation and trains the probe on the remainder. Every condition uses the same final-token layer-24 hidden state and the same frozen-backbone logistic regressor, with the regularization strength held fixed at $C{=}1.0$ across conditions rather than swept as in Appendix~\ref{app:probe-layer}, so that the only thing that varies is the label. For hard@$k$, we sample without replacement $k\in\{1,2,4,8,16,32,128\}$ outcomes from each question's recorded 128 tool-free rollouts and train on $y_q^{(k)}=\mathbf{1}[\hat p_q^{(k)}>0.5]$ with balanced class weights. Thus hard@$1$ uses one Bernoulli correctness outcome per question. Soft@$128$ instead uses the fractional target $f_q=n_q/128$ through an equivalent weighted cross-entropy objective: the positive and negative copies receive weights $f_q$ and $1-f_q$, followed by the same class balancing. \par \paragraph{Evaluation.} The held-out continuous target is $p_q=n_q/128$, computed from all 128 rollouts of each held-out question; no question contributes to both probe training and calibration evaluation. MAE and Spearman $\rho$ compare the knowledge score $s(q)$ directly with $p_q$. Held-out AUROC, Brier, 10-bin ECE, NLL, and calibration slope use the thresholded label $y_q=\mathbf{1}[p_q>0.5]$; slope is obtained by logistic regression of $y_q$ on the logit of $s(q)$, with one denoting ideal calibration.   All metrics in this audit are assessed in distribution on the held-out questions. For stochastic budgets, the table reports means and 95\% confidence intervals across 10 seeds for $k\le4$, five for $k\in\{8,16\}$, and three for $k{=}32$; the full-budget conditions are deterministic. \begin{table*}[t]\centering\scriptsize\setlength{\tabcolsep}{2.7pt}\resizebox{\textwidth}{!}{\begin{tabular}{lcccccccc}\toprule Target & Runs & Held-out AUROC & MAE & Spearman $\rho$ & Brier & ECE & NLL & Cal. slope \\ \midrule hard@$1$ & 10 &   $0.7982{\pm}0.0020$ & $0.2684{\pm}0.0013$ & $0.5213{\pm}0.0023$ & $0.1371{\pm}0.0009$ & $0.1075{\pm}0.0020$ & $0.5702{\pm}0.0034$ & $0.5702{\pm}0.0070$ \\ hard@$2$ & 10 &  $0.7977{\pm}0.0015$ & $0.2567{\pm}0.0009$ & $0.5152{\pm}0.0020$ & $0.1362{\pm}0.0007$ & $0.1047{\pm}0.0012$ & $0.5767{\pm}0.0030$ & $0.4931{\pm}0.0042$ \\ hard@$4$ & 10 &   $0.8026{\pm}0.0010$ & $0.2565{\pm}0.0008$ & $0.5248{\pm}0.0017$ & $0.1356{\pm}0.0006$ & $0.1052{\pm}0.0016$ & $0.5736{\pm}0.0025$ & $0.5078{\pm}0.0042$ \\ hard@$8$ & 5 &  $0.8035{\pm}0.0007$ & $0.2582{\pm}0.0007$ & $0.5265{\pm}0.0018$ & $0.1365{\pm}0.0007$ & $0.1069{\pm}0.0011$ & $0.5749{\pm}0.0017$ & $0.5122{\pm}0.0031$ \\ hard@$16$ & 5  & $0.8066{\pm}0.0011$ & $0.2575{\pm}0.0010$ & $0.5306{\pm}0.0019$ & $0.1357{\pm}0.0009$ & $0.1059{\pm}0.0021$ & $0.5719{\pm}0.0022$ & $0.5211{\pm}0.0041$ \\ hard@$32$ & 3 &   $0.8059{\pm}0.0006$ & $0.2583{\pm}0.0004$ & $0.5298{\pm}0.0009$ & $0.1361{\pm}0.0002$ & $0.1088{\pm}0.0029$ & $0.5734{\pm}0.0020$ & $0.5197{\pm}0.0039$ \\ hard@$128$ & 1 &  $0.8068$ & $0.2582$ & $0.5317$ & $0.1358$ & $0.1082$ & $0.5723$ & $0.5249$ \\ soft@$128$ & 1 &   $\mathbf{0.8173}$ & $0.2648$ & $\mathbf{0.5547}$ & $\mathbf{0.1258}$ & $\mathbf{0.1043}$ & $\mathbf{0.5270}$ & $\mathbf{0.7331}$ \\ \bottomrule\end{tabular}}\caption{Label-budget audit for the Qwen3-8B QA probe. Means are shown with 95\% confidence intervals when multiple label subsamples are available.  All metrics use the question-disjoint in-distribution holdout.}\label{tab:label_budget}\end{table*} 
\paragraph{Findings.} The hard-label curve is effectively flat: from hard@$1$ to hard@$128$,   held-out AUROC changes by $+0.0086$, Spearman $\rho$ by $+0.0104$, while ECE and NLL do not improve. More rollout samples therefore do not refine a hard target that is ultimately collapsed at $0.5$. By contrast, retaining the full $n/128$ target raises held-out AUROC by $0.0105$ and Spearman $\rho$ by $0.0230$, while improving Brier score, NLL, and calibration slope substantially relative to hard@$128$. The improvement is not uniform---continuous-target MAE is slightly worse and ECE changes little---so we treat $s(q)$ as an in-distribution-aligned knowledge score rather than as a universally calibrated probability. \par 
\paragraph{Cost.}
{Labeling the 20,000 QA training questions takes about 57 GPU-hours at
$K{=}128$ and about 0.45 GPU-hours (27 minutes) at $K{=}1$; fitting the
probe and the second-stage classifier takes minutes on CPU. \par }
\paragraph{Relation to prior $P(\mathrm{IK})$.} \citet{kadavath2022language} generated 30 outcomes per question and explicitly used the resulting binary copies to approximate a soft label while fine-tuning the language model and a value head; they also reported strong in-distribution calibration and weaker OOD calibration. Our contribution is not calibration by itself. The audit isolates a frozen-backbone, pre-generation linear probe and shows that thresholded supervision saturates at a single rollout per question in a large pooled QA set, while repeated rollouts add value only when their fractional pass-rate information is retained.

\section{Band Structure and Threshold Selection}
\label{app:band_thresholds}

{\emph{Adaptive-TIR}} partitions the pre-generation knowledge score into a
low-score TIR Band, an intermediate Uncertain Band, and a high-score
Tool-Free Band. This section describes how the two operating points
$(\tau_{\mathrm{low}},\tau_{\mathrm{high}})=(0.2,0.7)$ are obtained.

Importantly, the thresholds in this section are inference-time routing
thresholds applied to the trained probe score $s(q)$. They are distinct
from the $0.5$ empirical pass-rate threshold used to construct the
known/unknown labels for probe training.

\subsection{Threshold Selection}
\label{app:threshold_selection}

\begin{figure}[t]
\centering
\includegraphics[width=\columnwidth]{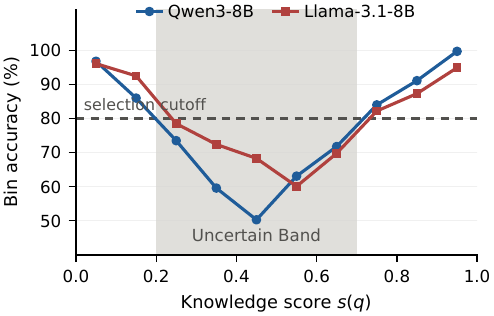}
\caption{Where the knowledge score stops being decisive. Knowledge scores on
the training data are binned in steps of $0.1$ and each point is the binary
classification accuracy within a bin. The bins that fall below the cutoff
form the Uncertain Band, which is the same interval for both backbones.}
\label{fig:band_bins}
\end{figure}

The two boundaries are read off the probe's own reliability profile rather
than tuned against downstream answer accuracy. We bin the knowledge score on
the training data in steps of $0.1$, measure the binary classification
accuracy of the thresholded score within each bin, and take the bins whose
accuracy falls below a fixed cutoff as the region where a direct decision is
not warranted. Those bins define the Uncertain Band; everything outside is
routed immediately.

Figure~\ref{fig:band_bins} shows that this criterion has a clean answer. The
sub-cutoff bins form a single contiguous run in both backbones, and the run
is the same one, giving $(\tau_{\mathrm{low}},\tau_{\mathrm{high}}) =
(0.2,0.7)$ for Qwen3-8B and Llama-3.1-8B alike under one shared cutoff. The
profile also shows why the middle of the score range is the problem: accuracy
there falls to roughly $50\%$ for Qwen3-8B and $60\%$ for Llama-3.1-8B, at or
near what a constant prediction would achieve, whereas the outermost bins
exceed $90\%$. The two backbones differ in how deep the trough goes---it is
sharper for Qwen3-8B and shallower for Llama-3.1-8B---but not in where it
lies.

The boundaries are therefore fixed once, on training data, before any
evaluation set is scored, and are then applied unchanged to every dataset,
backbone, and task domain, including the zero-shot sets.

\paragraph{Sensitivity to band width.}
{We vary the band width around its center of $0.45$ on the four QA}
datasets, keeping everything else fixed (Table~\ref{tab:band_sweep}).
Widening the band from $[0.30, 0.60]$ to $[0.10, 0.80]$ raises the
fraction of queries that receive a draft by up to $45.1$~pp, while mean
accuracy moves by at most $0.15$~pp. Over all $25$ combinations of
lower and upper bounds, accuracy changes by $-0.01$ to $+0.02$~pp for
Qwen3-8B and by $-0.31$ to $+0.09$~pp for Llama-3.1-8B. Within this
sweep the width therefore mainly controls computation; the sweep is
local and does not establish robustness to arbitrary shifts of the band.

\begin{table}[t]
\centering
\begin{tabular}{llccc}
\toprule
Backbone & Band & Acc (\%) & $\Delta$ & Draft (\%) \\
\midrule
Qwen3-8B     & $[0.30, 0.60]$ & 49.99 & $+0.01$ & 23.7 \\
Qwen3-8B     & $[0.20, 0.70]$ & 49.98 & --      & 40.5 \\
Qwen3-8B     & $[0.10, 0.80]$ & 49.98 & $0.00$  & 62.8 \\
\midrule
Llama-3.1-8B & $[0.30, 0.60]$ & 50.27 & $-0.15$ & 30.7 \\
Llama-3.1-8B & $[0.20, 0.70]$ & 50.43 & --      & 52.3 \\
Llama-3.1-8B & $[0.10, 0.80]$ & 50.35 & $-0.08$ & 75.8 \\
\bottomrule
\end{tabular}
\caption{Band-width sweep on QA (mean over four datasets). $\Delta$ is
the accuracy change in pp relative to the default band $[0.20, 0.70]$;
Draft is the share of queries routed to the short draft.}
\label{tab:band_sweep}
\end{table}

\subsection{Full Probe-Only Threshold-Sweep Results}
\label{app:probe_threshold_full}

Table~\ref{tab:probe_threshold_sweep_full} reports the raw values underlying
the compact comparison in Section~\ref{sec:probe_threshold_sweep}.

\begin{table*}[t]
\centering
\scriptsize
\setlength{\tabcolsep}{3.5pt}
\renewcommand{\arraystretch}{0.86}
\begin{tabular}{@{}llrrrrrrr@{}}
\toprule
& & \multicolumn{2}{c}{\emph{Adaptive-TIR}}
& \multicolumn{2}{c}{\emph{Probe-only} ($\tau{=}0.5$)}
& \multicolumn{3}{c}{Route-matched \emph{Probe-only}} \\
\cmidrule(lr){3-4}\cmidrule(lr){5-6}\cmidrule(lr){7-9}
Backbone & Dataset & Acc. & $r$ & Acc. & $r$ & $\tau$ & Acc. & $r$ \\
\midrule
\multirow{8}{*}{Qwen3-8B}
& NQ           & \textbf{44.1} & 68.6 & 43.6 & 77.1 & 0.40 & 43.2 & 68.7 \\
& HotpotQA     & \textbf{42.7} & 70.0 & 42.9 & 76.1 & 0.40 & 42.6 & 69.7 \\
& TriviaQA     & \textbf{75.3} & 42.9 & 75.6 & 52.6 & 0.40 & 74.8 & 41.9 \\
& PopQA        & \textbf{37.5} & 80.5 & 37.4 & 85.5 & 0.45 & 37.2 & 81.6 \\
& GSM8K        & \textbf{94.8} &  4.6 & 94.6 &  7.1 & 0.25 & 94.7 &  4.9 \\
& MATH-500     & 87.5          & 13.0 & 87.4 & 13.6 & 0.40 & \textbf{87.6} & 12.8 \\
& Minerva Math & \textbf{37.8} & 42.2 & 37.4 & 45.2 & 0.45 & 37.3 & 43.3 \\
& GSM-Plus     & \textbf{78.5} &  5.8 & 78.4 &  8.4 & 0.25 & \textbf{78.5} &  5.8 \\
\midrule
\multirow{8}{*}{Llama-3.1-8B}
& NQ           & \textbf{45.4} & 52.1 & 45.3 & 56.7 & 0.45 & 44.7 & 50.9 \\
& HotpotQA     & \textbf{38.2} & 62.1 & 38.1 & 65.1 & 0.45 & 37.8 & 61.1 \\
& TriviaQA     & \textbf{76.0} & 25.7 & 75.7 & 31.5 & 0.40 & 75.4 & 26.9 \\
& PopQA        & \textbf{34.0} & 64.1 & 33.8 & 66.6 & 0.45 & 33.8 & 62.6 \\
& GSM8K        & \textbf{76.5} & 13.8 & 76.3 & 15.4 & 0.30 & 75.8 & 13.6 \\
& MATH-500     & \textbf{44.2} & 38.2 & 43.8 & 38.8 & 0.50 & 43.8 & 38.8 \\
& Minerva Math & \textbf{21.2} & 44.9 & 20.9 & 44.9 & 0.55 & 21.0 & 45.6 \\
& GSM-Plus     & \textbf{57.4} & 20.2 & 57.2 & 22.0 & 0.40 & 56.9 & 20.6 \\
\bottomrule
\end{tabular}
\caption{Full \emph{Probe-only} threshold-sweep results. Accuracy and routing rate
$r$ are percentages; route-matched points use the closest $r$ after sweeping
$\tau$ in $0.05$ increments.}
\label{tab:probe_threshold_sweep_full}
\end{table*}

\section{Probe-Cascade Second Stage}
\label{app:extra}

\subsection{Candidate Signals and Deployed Features}
\label{app:cascade-features}

\paragraph{Draft generation.}
Queries in the Uncertain Band are answered once under a deliberately
answer-only prompt: the system message asks for nothing but the answer
inside \texttt{<answer>} tags, with no explanation, and the user message is
the question. Qwen3 backbones run with thinking disabled. Decoding is greedy
($T{=}0$) with a budget of $80$ tokens and no stop string, so a draft ends
only at the end-of-sequence token or at the budget. The draft is used solely
to produce the signals below; it is discarded once the routing decision is
made, and the answer eventually returned to the user comes from whichever
execution policy the router selects.

\paragraph{Token entropy.}
For generated token $t$ we compute
\begin{equation*}
H_t=-\!\!\sum_{v\in\mathrm{top}20(t)}\!\! p_{t,v}\log p_{t,v},
\qquad p_{t,v}=\exp(\ell_{t,v}),
\end{equation*}
over the twenty highest-probability tokens reported by the inference engine,
without renormalizing, so that $\sum_v p_{t,v}<1$. This truncated quantity
systematically underestimates the full-vocabulary entropy, but it is computed
identically for every query and every policy and is used only as a relative
signal. The sum runs over all generated tokens, with no filtering of special
tokens, and the three deployed statistics $\bar H$, $H_{\max}$, and
$H_{\mathrm{std}}$ are the mean, maximum, and standard deviation of
$\{H_t\}_{t=1}^{n_{\mathrm{gen}}}$.

\paragraph{Candidate signals.}
Six draft-derived signals were extracted and evaluated: the three entropy
statistics above, the length-normalized sequence log-probability, the
probability margin at the first answer token, and the number of tokens
emitted before the answer. Of these, only the entropy statistics are
deployed, and they enter the second stage together with the pre-generation
knowledge score, giving the four features of Section~\ref{sec:cascade_stage}.
Figure~\ref{fig:entropy} shows all six, which is why it lists more signals
than the deployed feature vector contains; Appendix~\ref{app:cascade-ablation}
reports what each contributes.

\subsection{Feature Ablation}
\label{app:cascade-ablation}

\begin{table}[t]
\centering
\small
\setlength{\tabcolsep}{5pt}
\begin{tabular}{@{}lcc@{}}
\toprule
Signal & NQ & HotpotQA \\
\midrule
Mean entropy            & 0.626 & 0.629 \\
Max entropy             & 0.626 & 0.624 \\
Std entropy             & 0.623 & 0.625 \\
Sequence log-probability & {0.615} & 0.620 \\
Answer margin           & 0.529 & 0.516 \\
Tokens to answer        & 0.514 & 0.539 \\
\midrule
Knowledge score $s$     & 0.644 & 0.678 \\
$s$ $+$ entropy (deployed) & \textbf{0.671} & \textbf{0.686} \\
\bottomrule
\end{tabular}
\caption{Uncertain-Band AUROC of each candidate signal and of the deployed
feature set, on the same queries as Figure~\ref{fig:entropy}. Single signals
are scored in whichever direction is predictive; the last two rows are
five-fold cross-validated.}
\label{tab:cascade_ablation}
\end{table}

Table~\ref{tab:cascade_ablation} separates the candidate signals into three
groups. The answer margin and the number of tokens before the answer are
close to chance inside the band ($0.514$--$0.539$) and carry no usable
signal there. The three entropy statistics are the strongest individual
draft signals ($0.623$--$0.629$) and are retained. Sequence log-probability
sits just below them ({$0.615$}--$0.620$); it is not weak, but it is an
aggregate of the same per-token distribution that the entropy statistics
already summarize, so we keep the entropy group rather than add a second
view of the same quantity.

The knowledge score alone reaches $0.644$ and $0.678$, above every
individual draft signal, and combining it with the entropy statistics adds
$2.7$ and $0.8$ points. This is the direct evidence that the draft carries
information the pre-generation state does not: neither source is redundant
with the other. Within the entropy group the choice of summary matters
little---mean entropy alone comes within $0.002$ AUROC of the three-statistic
head---so the gain comes from measuring generation confidence at all, not
from a particular moment of its distribution.

\subsection{Classifier Family}
\label{app:cascade-classifier}

\begin{table}[t]
\centering
\small
\setlength{\tabcolsep}{4pt}
\begin{tabular}{@{}lcccc@{}}
\toprule
& \multicolumn{2}{c}{QA} & \multicolumn{2}{c}{Math} \\
\cmidrule(lr){2-3}\cmidrule(lr){4-5}
Classifier & Qwen3 & Llama3 & Qwen3 & Llama3 \\
\midrule
Knowledge score alone   & 0.683 & 0.712 & 0.567 & 0.574 \\
\midrule
Linear (deployed)       & 0.695 & \textbf{0.723} & 0.674 & \textbf{0.684} \\
Quadratic               & 0.696 & \textbf{0.723} & 0.667 & 0.675 \\
Cubic                   & \textbf{0.696} & 0.723 & 0.667 & 0.670 \\
Random forest           & 0.694 & 0.721 & \textbf{0.674} & 0.680 \\
Gradient boosting       & 0.694 & 0.718 & 0.672 & 0.628 \\
MLP (32)                & 0.695 & 0.709 & 0.621 & 0.637 \\
\bottomrule
\end{tabular}
\caption{Five-fold out-of-fold AUROC inside the Uncertain Band when the
second-stage classifier is swapped on identical features, measured on the
Uncertain-Band portion of the QA and mathematics training data. The first row
is the pre-generation knowledge score used alone, as a floor. Bold marks the
best learned head per column.}
\label{tab:cascade_classifier}
\end{table}

Table~\ref{tab:cascade_classifier} varies the classifier while holding the
four features fixed. Two things follow. First, every learned head clears the
knowledge-score floor, and by far the most on mathematics: about one point of
AUROC on QA against roughly eleven on mathematics, where the pre-generation
score alone is barely better than chance. The second stage is therefore doing
most of its work exactly where the first stage has least to say.

Second, the choice of head is not load-bearing. On QA the families span
$0.2$ and $1.4$ points for Qwen3-8B and Llama-3.1-8B; the spread is wider on
mathematics, but so are the intervals there, and the $95\%$ confidence
intervals of the competing heads overlap in every column. The linear head is
the best in one of the four settings and within $0.1$ points of the best in
the other three, while more expressive families buy nothing systematic---the
MLP is the weakest head on {two} of four. We therefore deploy the linear
head: the discriminative content is in the features, not in the model that
combines them. Because this comparison is run on held-out folds of the
training data, its absolute values are not comparable with the
evaluation-set figures of Table~\ref{tab:cascade_ablation}; the classifier
choice, like every other design decision, is made without consulting the
evaluation sets.

\section{Complete Experimental Record}
\label{app:full}

{Table}~\ref{tab:full_results} expands Table~\ref{tab:main_results} with the change of every cell relative to \emph{TIR} within the same block: absolute percentage points for accuracy and relative percentages for all other metrics.

\begin{table*}[t]
\scriptsize
\renewcommand{\deltafont}{\tiny}%
\renewcommand{\arraystretch}{0.7}%
\setlength{\tabcolsep}{3pt}%
\setlength{\aboverulesep}{0.12ex}%
\setlength{\belowrulesep}{0.18ex}%
\centering
\begin{tabular}{@{}cllcccccccccccc@{}}
\toprule
 & & & \multicolumn{6}{c}{Qwen3-8B} & \multicolumn{6}{c}{Llama-3.1-8B} \\
\cmidrule(lr){4-9}\cmidrule(lr){10-15}
Task & Dataset & Policy
& Over\%$\downarrow$ & Harm\%$\downarrow$ & $r$\%$\downarrow$ & $c\downarrow$ & Acc\%$\uparrow$ & \emph{TF}
& Over\%$\downarrow$ & Harm\%$\downarrow$ & $r$\%$\downarrow$ & $c\downarrow$ & Acc\%$\uparrow$ & \emph{TF} \\
\midrule
\multirow{12}{*}{\rotatebox[origin=c]{90}{QA}}& NQ& \emph{TIR}& 61.6                      & 17.7                      & 100.0                     & 1.15                      & 43.0                      & \multirow{3}{*}{32.4}     & 96.1                      & 27.5                      & 100.0                     & 1.50                      & 45.1                      & \multirow{3}{*}{40.3}      \\
&& \emph{Probe-only}& 35.0\gd{43.2\%}           & 10.8\gd{39.0\%}           & 77.1\gd{22.9\%}           & 0.99\gd{13.9\%}           & 43.6\gu{0.6pp}            &                           & 34.4\gd{64.2\%}           & 11.9\gd{56.7\%}           & 56.7\gd{43.3\%}           & 0.92\gd{38.7\%}           & 45.3\gu{0.2pp}            &                            \\
&& \textbf{\emph{Adaptive-TIR}}& \textbf{27.4}\gd{55.5\%}  & \textbf{8.8}\gd{50.3\%}   & \textbf{68.6}\gd{31.4\%}  & \textbf{0.93}\gd{19.1\%}  & \textbf{44.1}\gu{1.1pp}   &                           & \textbf{28.8}\gd{70.0\%}  & \textbf{10.6}\gd{61.5\%}  & \textbf{52.1}\gd{47.9\%}  & \textbf{0.85}\gd{43.3\%}  & \textbf{45.4}\gu{0.3pp}   &                            \\
\cmidrule(lr){2-15}
& HotpotQA& \emph{TIR}& 75.1                      & 15.6                      & 100.0                     & 2.24                      & \textbf{43.2}             & \multirow{3}{*}{29.3}     & 99.7                      & 33.8                      & 100.0                     & 2.63                      & 37.0                      & \multirow{3}{*}{31.5}      \\
&& \emph{Probe-only}& 34.0\gd{54.7\%}           & 9.6\gd{38.5\%}            & 76.1\gd{23.9\%}           & 1.78\gd{20.5\%}           & 42.9\bd{0.3pp}            &                           & 35.7\gd{64.2\%}           & 15.9\gd{53.0\%}           & 65.1\gd{34.9\%}           & 1.77\gd{32.7\%}           & 38.1\gu{1.1pp}            &                            \\
&& \textbf{\emph{Adaptive-TIR}}& \textbf{27.9}\gd{62.8\%}  & \textbf{8.2}\gd{47.4\%}   & \textbf{70.0}\gd{30.0\%}  & \textbf{1.67}\gd{25.4\%}  & 42.7\bd{0.5pp}            &                           & \textbf{31.3}\gd{68.6\%}  & \textbf{14.6}\gd{56.8\%}  & \textbf{62.1}\gd{37.9\%}  & \textbf{1.71}\gd{35.0\%}  & \textbf{38.2}\gu{1.2pp}   &                            \\
\cmidrule(lr){2-15}
& TriviaQA& \emph{TIR}& 65.4                      & 9.3                       & 100.0                     & 1.12                      & 74.7                      & \multirow{3}{*}{65.7}     & 99.8                      & 14.9                      & 100.0                     & 1.84                      & 75.1                      & \multirow{3}{*}{73.8}      \\
&& \emph{Probe-only}& 25.2\gd{61.5\%}           & 4.5\gd{51.6\%}            & 52.6\gd{47.4\%}           & 0.72\gd{35.7\%}           & \textbf{75.6}\gu{0.9pp}   &                           & 21.4\gd{78.6\%}           & 6.1\gd{59.1\%}            & 31.5\gd{68.5\%}           & 0.71\gd{61.4\%}           & 75.7\gu{0.6pp}            &                            \\
&& \textbf{\emph{Adaptive-TIR}}& \textbf{18.1}\gd{72.3\%}  & \textbf{3.4}\gd{63.4\%}   & \textbf{42.9}\gd{57.1\%}  & \textbf{0.62}\gd{44.6\%}  & 75.3\gu{0.6pp}            &                           & \textbf{15.7}\gd{84.3\%}  & \textbf{4.8}\gd{67.8\%}   & \textbf{25.7}\gd{74.3\%}  & \textbf{0.60}\gd{67.4\%}  & \textbf{76.0}\gu{0.9pp}   &                            \\
\cmidrule(lr){2-15}
& PopQA& \emph{TIR}& 75.1                      & 14.1                      & 100.0                     & 2.05                      & \textbf{37.8}             & \multirow{3}{*}{24.0}     & 93.7                      & 29.9                      & 100.0                     & 1.49                      & 33.2                      & \multirow{3}{*}{30.8}      \\
&& \emph{Probe-only}& 44.8\gd{40.3\%}           & 10.6\gd{24.8\%}           & 85.5\gd{14.5\%}           & 1.91\gd{6.8\%}            & 37.4\bd{0.4pp}            &                           & 31.8\gd{66.1\%}           & 15.9\gd{46.8\%}           & 66.6\gd{33.4\%}           & 1.06\gd{28.9\%}           & 33.8\gu{0.6pp}            &                            \\
&& \textbf{\emph{Adaptive-TIR}}& \textbf{35.3}\gd{53.0\%}  & \textbf{8.8}\gd{37.6\%}   & \textbf{80.5}\gd{19.5\%}  & \textbf{1.84}\gd{10.2\%}  & 37.5\bd{0.3pp}            &                           & \textbf{28.6}\gd{69.5\%}  & \textbf{15.0}\gd{49.8\%}  & \textbf{64.1}\gd{35.9\%}  & \textbf{1.02}\gd{31.5\%}  & \textbf{34.0}\gu{0.8pp}   &                            \\
\cmidrule(lr){1-15}\morecmidrules\cmidrule(lr){1-15}
\multirow{12}{*}{\rotatebox[origin=c]{90}{Math}}& GSM8K& \emph{TIR}& 54.8                      & 1.7                       & 100.0                     & 0.96                      & 93.3                      & \multirow{3}{*}{94.8}     & 73.8                      & 7.6                       & 100.0                     & 1.52                      & 74.7                      & \multirow{3}{*}{75.5}      \\
&& \emph{Probe-only}& 3.9\gd{92.9\%}            & 0.4\gd{76.5\%}            & 7.1\gd{92.9\%}            & 0.10\gd{89.6\%}           & 94.6\gu{1.3pp}            &                           & 8.0\gd{89.2\%}            & 1.5\gd{80.3\%}            & 15.4\gd{84.6\%}           & 0.28\gd{81.6\%}           & 76.3\gu{1.6pp}            &                            \\
&& \textbf{\emph{Adaptive-TIR}}& \textbf{2.4}\gd{95.6\%}   & \textbf{0.2}\gd{88.2\%}   & \textbf{4.6}\gd{95.4\%}   & \textbf{0.04}\gd{95.8\%}  & \textbf{94.8}\gu{1.5pp}   &                           & \textbf{6.3}\gd{91.5\%}   & \textbf{1.2}\gd{84.2\%}   & \textbf{13.8}\gd{86.2\%}  & \textbf{0.22}\gd{85.5\%}  & \textbf{76.5}\gu{1.8pp}   &                            \\
\cmidrule(lr){2-15}
& MATH-500& \emph{TIR}& 37.1                      & 0.9                       & 100.0                     & 0.65                      & 85.8                      & \multirow{3}{*}{88.2}     & 88.7                      & 29.1                      & 100.0                     & 2.06                      & 43.8                      & \multirow{3}{*}{40.6}      \\
&& \emph{Probe-only}& 4.6\gd{87.6\%}            & 0.1\gd{88.9\%}            & 13.6\gd{86.4\%}           & 0.08\gd{87.7\%}           & 87.4\gu{1.6pp}            &                           & 15.3\gd{82.8\%}           & 6.8\gd{76.6\%}            & 38.8\gd{61.2\%}           & 0.85\gd{58.7\%}           & 43.8\gu{0.0pp}            &                            \\
&& \textbf{\emph{Adaptive-TIR}}& \textbf{4.5}\gd{87.9\%}   & \textbf{0.0}\gd{100.0\%}  & \textbf{13.0}\gd{87.0\%}  & \textbf{0.07}\gd{89.2\%}  & \textbf{87.5}\gu{1.7pp}   &                           & \textbf{13.3}\gd{85.0\%}  & \textbf{6.4}\gd{78.0\%}   & \textbf{38.2}\gd{61.8\%}  & \textbf{0.80}\gd{61.2\%}  & \textbf{44.2}\gu{0.4pp}   &                            \\
\cmidrule(lr){2-15}
& Minerva Math& \emph{TIR}& 47.9                      & 2.1                       & 100.0                     & 0.75                      & 37.0                      & \multirow{3}{*}{35.5}     & 85.5                      & 45.5                      & 100.0                     & 1.68                      & \textbf{22.8}             & \multirow{3}{*}{18.5}      \\
&& \emph{Probe-only}& 22.3\gd{53.4\%}           & 1.3\gd{38.1\%}            & 45.2\gd{54.8\%}           & 0.37\gd{50.7\%}           & 37.4\gu{0.4pp}            &                           & 40.5\gd{52.6\%}           & 21.2\gd{53.4\%}           & \textbf{44.9}\gd{55.1\%}  & 0.78\gd{53.6\%}           & 20.9\bd{1.9pp}            &                            \\
&& \textbf{\emph{Adaptive-TIR}}& \textbf{20.8}\gd{56.6\%}  & \textbf{1.0}\gd{52.4\%}   & \textbf{42.2}\gd{57.8\%}  & \textbf{0.28}\gd{62.7\%}  & \textbf{37.8}\gu{0.8pp}   &                           & \textbf{38.2}\gd{55.3\%}  & \textbf{20.0}\gd{56.0\%}  & \textbf{44.9}\gd{55.1\%}  & \textbf{0.73}\gd{56.5\%}  & 21.2\bd{1.6pp}            &                            \\
\cmidrule(lr){2-15}
& GSM-Plus& \emph{TIR}& 62.4                      & 2.7                       & 100.0                     & 0.98                      & 77.2                      & \multirow{3}{*}{78.4}     & 80.7                      & 13.9                      & 100.0                     & 1.59                      & 56.1                      & \multirow{3}{*}{55.4}      \\
&& \emph{Probe-only}& 5.0\gd{92.0\%}            & 0.3\gd{88.9\%}            & 8.4\gd{91.6\%}            & 0.12\gd{87.8\%}           & 78.4\gu{1.2pp}            &                           & 13.9\gd{82.8\%}           & 3.7\gd{73.4\%}            & 22.0\gd{78.0\%}           & 0.37\gd{76.7\%}           & 57.2\gu{1.1pp}            &                            \\
&& \textbf{\emph{Adaptive-TIR}}& \textbf{2.7}\gd{95.7\%}   & \textbf{0.0}\gd{100.0\%}  & \textbf{5.8}\gd{94.2\%}   & \textbf{0.04}\gd{95.9\%}  & \textbf{78.5}\gu{1.3pp}   &                           & \textbf{11.7}\gd{85.5\%}  & \textbf{3.2}\gd{77.0\%}   & \textbf{20.2}\gd{79.8\%}  & \textbf{0.32}\gd{79.9\%}  & \textbf{57.4}\gu{1.3pp}   &                            \\
\bottomrule
\end{tabular}
\caption{Per-cell changes relative to \emph{TIR}, expanding
Table~\ref{tab:main_results}. Values are identical to the main table; annotations
give the change vs.\ \emph{TIR} within the same block (absolute pp for accuracy,
relative \% for all other metrics; \textcolor{better}{green}\,=\,better,
\textcolor{worse}{red}\,=\,worse). \emph{TF}: accuracy of the \emph{Tool-Free}
baseline, shown once per block as a reference for all three policies; it is a
reference column and receives neither bold nor annotations. Bold marks the best
value per column within each block.}
\label{tab:full_results}
\end{table*}

\section{Baselines, Latency, and Limitations}
\label{app:misc}

\subsection{Baseline Gate Implementations}
\label{app:baselines}

\paragraph{Verbal $P(\mathrm{Yes})$.}
The verbalized self-knowledge baseline asks the model directly, appending a
single self-assessment instruction to the question:

\begin{quote}\small
\{question\}

Do you know the answer to this question from your own knowledge, without any
tools? Answer with a single word: Yes or No.
\end{quote}

\noindent This is rendered as the only user message under the same conditions
as the probe input---chat template with the generation prompt appended, and
thinking disabled for Qwen3 (Appendix~\ref{app:probe-extraction}). Both
estimates are taken without generation, at the final prompt position; the
verbal baseline differs in that its prompt carries the self-assessment
instruction and its estimate is read from the output distribution rather than
from the hidden state.

We score the answer without generating it. Applying a log-softmax to the
logits at the final prompt position, we pool the first-token ids of
$\{$``Yes'', ``\,Yes'', ``yes''$\}$ and of $\{$``No'', ``\,No'', ``no''$\}$
and contrast them,
\begin{equation*}
P(\mathrm{Yes})=\sigma\!\left(
\log\!\!\sum_{t\in\mathrm{Yes}}\!\!p_t \;-\; \log\!\!\sum_{t\in\mathrm{No}}\!\!p_t
\right).
\end{equation*}
Normalizing over the two options rather than the full vocabulary keeps the
score well behaved when probability mass sits on tokens that are neither
``Yes'' nor ``No''.

\paragraph{FLARE and DRAGIN.}
Both generation-time triggers are taken from their public implementations and
run unmodified apart from the backbone and the retriever, which are replaced
by the ones used throughout this paper so that all policies query identical
tool infrastructure (Appendix~\ref{app:setup-tools}).

\subsection{Baseline Operating Points}
\label{app:baseline-curves}

Neither baseline exposes a call budget directly. FLARE and DRAGIN fire
retrieval from a trigger evaluated during generation, so the number of
executed calls is an outcome of decoding rather than a setting. We therefore
tuned each baseline's trigger threshold so that its realized retrieval count
and generation length came as close to \emph{Adaptive-TIR}'s as we could
bring them, and we report the operating point reached this way. Exact
budget matching is not attainable under a generation-time trigger, and this
is a limitation of the comparison in
Table~\ref{tab:external_baselines}.

What makes the comparison interpretable despite this is the direction of the
residual mismatch. In $15$ of the $16$ baseline--setting comparisons,
\emph{Adaptive-TIR} is simultaneously more accurate and cheaper, so it is not
buying accuracy with extra tool use. The single exception is Qwen3-8B on
PopQA against FLARE, where \emph{Adaptive-TIR} is $11.7$ points more accurate
while executing $0.25$ more calls per query. The accuracy gap over these
triggers therefore cannot be attributed to an unequal tool budget.

\subsection{Additional Routing Baselines}
\label{app:additional_baselines}

{On 500 questions per QA dataset, we compare against routers built on}
other signals. A sequence log-probability router reaches $46.9\%$
(Qwen3-8B) and $42.4\%$ (Llama-3.1-8B) accuracy against $47.4\%$ and
$42.4\%$ for \emph{Adaptive-TIR} refit on the same data, but spends
$686$ and $241$ routing tokens per query against $4.7$ and $2.3$.
Question-complexity and retrieval-confidence routers reach
$46.2\%/40.0\%$ and at best $46.6\%/40.1\%$. Replacing the linear probe
with nonlinear ones gives no consistent gain (Qwen3-8B AUROC $0.824$
linear, $0.826$ best nonlinear). We did not evaluate semantic-entropy
routing or a router that directly optimizes the accuracy--cost
trade-off.

\subsection{Latency Measurement Protocol}
\label{app:e7}

\paragraph{What is timed.}
Latency is reported as single-user latency, not throughput. Generation is
timed one query at a time, with continuous batching disabled, so the numbers
describe a user waiting for one answer rather than a server amortizing many.
Measurements run on one H200 GPU in \texttt{bfloat16}, and the dense
retriever runs on the same host, so the local-retrieval panel contains no
network latency.

The probe and the short draft are not inside that timer. Each was measured
separately as a constant and added afterwards, so a policy's latency is
\begin{equation*}
T = T_{\mathrm{gen}} + T_{\mathrm{gate}}
  + \rho_{\mathrm{unc}}\,T_{\mathrm{draft}}
  + \bar{c}\,T_{\mathrm{tool}},
\end{equation*}
where $\rho_{\mathrm{unc}}$ is the fraction of queries reaching the Uncertain
Band and $\bar{c}$ the mean executed calls per query. The gate---one forward
pass with no generation---costs $33$--$35$\,ms, and the $80$-token draft
costs $0.18$\,s on Qwen3-8B and $0.14$\,s on Llama-3.1-8B. Both are small
enough that the routing overhead is dominated by whatever generation the
chosen policy then performs.

\paragraph{The search-API panel is a substitution, not a run.}
We did not execute the pipeline against a hosted search API. We measured what
one such call costs and substituted it for the retrieval round-trip in the
local measurements, leaving every other component unchanged. The substituted
constant, $6.75$\,s per realized call, is the mean of twelve sequential
SerpAPI calls issued with real NQ test queries against the Google engine.
Twelve calls is a small sample and a hosted API's latency varies with load
and network conditions, so the right reading of that panel is how the savings
scale as a tool becomes expensive, not a prediction of latency for any
particular deployment.

\subsection{Limitations}
\label{app:limitations}

Four limitations bound what these results establish. First, supervision is
not free: fitting a probe requires paired \emph{Tool-Free} rollouts, and
while the label budget can be cut to a single rollout per question
(Appendix~\ref{app:calibration}), it cannot be cut to zero. Second, the probe
is model- and domain-specific. Its layer and weights are refit for each
backbone and for each of the two domains, so the method transfers while the
weights do not. Third, every operating point---the label threshold, the band
boundaries, and the classifier---is fixed on training data from these two
backbones, and the confidence intervals we report
(Appendix~\ref{app:stats}) cover variation from repeated generation on a
fixed question set, not the uncertainty of having drawn that set, and are
uncorrected for testing sixteen settings. Fourth, the setting is
single-turn: we study one question answered under one policy, and we do not
examine multi-turn agentic use, where invocation decisions compound and an
early unnecessary call can shape everything after it.

\subsection{Qualitative Examples}
\label{app:cases}

Two paired rollouts illustrate how an unnecessary call turns a correct answer
into an incorrect one, and that it happens for different reasons in the two
domains.

\begin{table*}[t]
\small
\setlength{\tabcolsep}{6pt}
\begin{tabular}{@{}p{0.47\textwidth}p{0.47\textwidth}@{}}
\toprule
\multicolumn{2}{@{}l}{\textbf{NQ:} \emph{``what year did seven nation army
come out''} \quad Gold: \textbf{2003}} \\
\midrule
\emph{Tool-Free} \textcolor{better}{\checkmark} &
\emph{TIR} \textcolor{worse}{$\times$} \\
\midrule
\texttt{<think>} The Seven Nation Army is a song by The White Stripes. I
remember that the song was part of their album ``Elephant,'' which was
released in 2003. \emph{[...]} Let me think about the song ``Seven Nation
Army.'' I believe it was on the ``Elephant'' album, which was released in
2003. \emph{[...]} So the answer should be 2003. \texttt{</think>}

\texttt{<answer>} 2003 \texttt{</answer>}
&
\texttt{<think>} I know it's a song by The White Stripes. Let me confirm the
release year. I should use the search function to check. \emph{[...]} The
song is from their album ``De Stijl'', which came out in 2001. So the answer
is 2001. \texttt{</think>}

\texttt{<tool\_call>} \{"name": "search", "arguments": \{"query": "Seven
Nation Army release year"\}\} \texttt{</tool\_call>}

\texttt{<tool\_response>} \emph{[five passages on cover versions, remixes,
and the origin of the title; none states a release year]}
\texttt{</tool\_response>}

\texttt{<think>} From the search results \emph{[...]} One of the passages
mentions that the album ``De Stijl'' was released in 2001, and ``Seven Nation
Army'' is from that album. \emph{[...]} everything points to 2001.
\texttt{</think>}

\texttt{<answer>} 2001 \texttt{</answer>}
\\
\bottomrule
\end{tabular}
\caption{A harmful search call on Qwen3-8B. The retrieved passages do not
contain the release year, yet the model attributes to them a claim they never
make and abandons the answer it had reached unaided. Trajectories are
abridged; wording is unchanged.}
\label{tab:case_qa}
\end{table*}

\begin{table*}[t]
\small
\setlength{\tabcolsep}{6pt}
\begin{tabular}{@{}p{0.47\textwidth}p{0.47\textwidth}@{}}
\toprule
\multicolumn{2}{@{}l}{\textbf{GSM8K:} \emph{``Carly had 80 cards, 2/5 of the
cards had the letter A [...] How many of the cards had the letter D on
them?''} \quad Gold: \textbf{9}} \\
\midrule
\emph{Tool-Free} \textcolor{better}{\checkmark} &
\emph{TIR} \textcolor{worse}{$\times$} \\
\midrule
\emph{[...]} assigned to D: $\text{Cards with D}=9$.

\emph{Final Verification.} Let's confirm that the total number of cards adds
up to 80: $32\,(\text{A})+24\,(\text{B})+15\,(\text{C})+9\,(\text{D})=80$.
This confirms our calculation is accurate.

$\boxed{9}$
&
\texttt{<think>} Let's try to solve this problem step by step \emph{using
multiple python code calls}. So, Carly has 80 cards total. \emph{[...]} Let
me write a Python code snippet for that. \texttt{</think>}
\texttt{<tool\_call>} \{"code": "2/5 * 80"\} $\rightarrow$ \texttt{32.0}

\texttt{<think>} so 2/5 of 80 is 32 \emph{[...]} the remaining cards after
removing those with A would be 80 - 32. \texttt{</think>}
\texttt{<tool\_call>} \{"code": "80 - 32"\} $\rightarrow$ \texttt{48}

\texttt{<think>} Now, 1/2 of these remaining cards have the letter B.
\texttt{</think>}
\texttt{<tool\_call>} \{"code": "1/2 * 48"\} $\rightarrow$ \texttt{24.0}

\texttt{<think>} subtracting those from the remaining cards gives us 48 - 24.
\texttt{</think>}
\texttt{<tool\_call>} \{"code": "48 - 24"\} $\rightarrow$ \texttt{24}

\texttt{<think>} The problem states that 5/8 of these have the letter C.
\texttt{</think>}
\texttt{<tool\_call>} \{"code": "5/8 * 24"\} $\rightarrow$ \texttt{15.0}

\texttt{<think>} Subtracting those from the remaining 24 cards gives us
24 - 15. \texttt{</think>}
\texttt{<tool\_call>} \{"code": "24 - 15"\} $\rightarrow$ \emph{round budget
exhausted; the trajectory ends without an answer}
\\
\bottomrule
\end{tabular}
\caption{An over-called arithmetic problem on Qwen3-8B, which the model
solves unaided in every one of its \emph{Tool-Free} rollouts. Under \emph{TIR} it
announces at the outset that it will use several code calls and then spends
one on each elementary operation, reasoning correctly between them. Every
returned value is right, but the round budget is spent before the final
answer is written. Here the cost of over-calling is not a wrong tool result
but the budget it consumes.}
\label{tab:case_math}
\end{table*}

\end{document}